%% file: paper.tex
\documentclass[11pt]{article}
\usepackage[margin=1in]{geometry}
\usepackage{amsmath,amssymb,booktabs,graphicx,array,tabularx}
\usepackage{etoolbox,float,lscape}
\newcolumntype{H}[1]{>{\raggedright\arraybackslash\hangindent=2em\hangafter=1}p{#1}}
\newcolumntype{R}[1]{>{\raggedright\arraybackslash}p{#1}}
\usepackage{xcolor,colortbl,tikz}
\usetikzlibrary{patterns}
\definecolor{paperlink}{HTML}{30566A}
\definecolor{otoriBlue}{HTML}{213246}
\definecolor{otoriInk}{HTML}{272D35}
\definecolor{otoriRule}{HTML}{C9CDD2}
\definecolor{otoriRust}{HTML}{A8452C}
\definecolor{exhibitRoyal}{HTML}{365691}
\colorlet{exhibitFrame}{exhibitRoyal!70!white}
\definecolor{exhibitSky}{HTML}{DBEBFA}
\definecolor{exhibitCream}{HTML}{FDF4EB}
\colorlet{otoriLake}{paperlink}
\definecolor{otoriMist}{HTML}{BDCECD}
\definecolor{otoriSlate}{HTML}{506B77}
\definecolor{otoriSky}{HTML}{9CC8FF}
\definecolor{otoriCoral}{HTML}{FF9E84}
\definecolor{otoriMoss}{HTML}{3F7A3A}
\pgfdeclareverticalshading{exhibit rim}{100bp}{
  color(0bp)=(exhibitCream);
  color(45bp)=(exhibitSky!40!exhibitCream);
  color(100bp)=(exhibitSky)}
\usepackage[colorlinks,allcolors=paperlink]{hyperref}
\usepackage[figure]{hypcap}
\hypersetup{pdftitle={ITDRBench: An Agent in a China Shop},
  pdfauthor={Steven Dashevsky, Roy Hajaj, Amit Berger, Yoav Ravid},pdfkeywords={identity security, incident response, agent evaluation}}
\AddToHook{env/thebibliography/begin}{\small\setlength{\itemsep}{2pt}\Urlmuskip=0mu plus 2mu\relax\raggedright}
\makeatletter\@secpenalty=0\makeatother
\makeatletter
\pretocmd{\@makecaption}{\small}{}{\PackageError{paper}{Cannot set caption type size}{}}
\renewcommand{\fnum@figure}{\textbf{\figurename~\thefigure}}
\renewcommand{\fnum@table}{\textbf{\tablename~\thetable}}
\makeatother
\AtBeginEnvironment{figure}{\setlength{\abovecaptionskip}{6pt}\setlength{\belowcaptionskip}{0pt}}
\AtBeginEnvironment{table}{\setlength{\abovecaptionskip}{0pt}\setlength{\belowcaptionskip}{5pt}}
\makeatletter
\let\PaperCaptionLink\Hy@raisedlink

\patchcmd{\@caption}{\Hy@raisedlink}{\PaperCaptionLink}{}{%
  \PackageError{paper}{Cannot patch the caption destination}{}}
\apptocmd{\landscape}{%
  \pdfpagewidth=\paperheight
  \pdfpageheight=\paperwidth
  \textwidth=\linewidth
  \let\PaperCaptionLink\PaperInlineCaptionLink%
  \pagestyle{empty}%
}{}{\PackageError{paper}{Cannot set landscape page layout}{}}
\renewcommand{\LS@rot}{%
  \setbox\@outputbox\vbox{\offinterlineskip
    \box\@outputbox
    \vbox to 0pt{\kern20pt\hbox to \linewidth{\hfil\thepage\hfil}\vss}}}
\makeatother
\title{ITDRBench: An Agent in a China Shop}
\newcommand{\PaperSubtitle}{Measuring Agent Response to Identity Breaches in a Running Enterprise}
\author{Steven Dashevsky, Roy Hajaj, Amit Berger, Yoav Ravid}
\date{}
\input{tables/incident-work.tex}
\newcommand{\WorkCell}[1]{\tikz[baseline=(v.base)]{
  \pgfmathsetmacro{\tone}{min(56,1.7*#1)}
  \fill[exhibitRoyal!\tone!white] (0,0) rectangle (36pt,12pt);
  \node[inner sep=0pt,text=black] (v) at (18pt,6pt) {#1};}}

\newcommand{\ExhibitTitle}[1]{%
  \par\noindent\makebox[\linewidth][l]{\normalsize\bfseries\color{otoriBlue}#1}%
  \par\nobreak\vspace{5pt}}
\newsavebox{\exhibitcontents}
\newenvironment{exhibitcard}{%
  \begin{lrbox}{\exhibitcontents}%
  \begin{minipage}{\linewidth}\centering
}{%
  \end{minipage}%
  \end{lrbox}%
  \noindent\makebox[\linewidth][c]{%
    \tikz[baseline=(card.south)]{%
      \node[inner xsep=6pt,inner ysep=6pt,outer sep=0pt] (card)
        {\usebox{\exhibitcontents}};
      \coordinate (innerSW) at ([xshift=1.5pt,yshift=1.5pt]card.south west);
      \coordinate (innerNE) at ([xshift=-1.5pt,yshift=-1.5pt]card.north east);
      \begin{scope}[even odd rule,rounded corners=1.5pt]
        \clip
          (card.south west) rectangle (card.north east)
          (innerSW) rectangle (innerNE);
        \shade[shading=exhibit rim] (card.south west) rectangle (card.north east);
      \end{scope}
      \draw[exhibitFrame,line width=.45pt,rounded corners=1.5pt]
        (card.south west) rectangle (card.north east);
    }%
  }\par
}
\makeatletter
\renewcommand{\@maketitle}{\vspace*{-61pt}\begin{center}
  {\color{otoriInk}\Huge\@title\par}
  \smallskip
  {\color{otoriBlue}\large\PaperSubtitle\par}
  \smallskip
  {\small\@author\\Otori AI\par\vspace{-\baselineskip}}
\end{center}}
\makeatother
\begin{document}
\maketitle
\enlargethispage{12pt}
\input{tables/evaluation-counts.tex}
\input{tables/pooled-counts.tex}
\input{tables/pooled-read-counts.tex}
\input{tables/resource-counts.tex}
\newcommand{\LedgerCount}[2]{\csname ledger@#1@#2\endcsname}
\begingroup
\setlength{\leftmargini}{0pt}
\begin{abstract}
In a live incident, a defensive agent must manage the tension between acting quickly to contain the attacker and keeping production workloads running. A change can be urgent before the agent knows which services it could disrupt. Checking dependencies can narrow the response and protect those services. The attacker can still cause damage or take data during those checks.

In an identity breach, the same access can let an intruder take data and let an application serve legitimate requests. ITDRBench tracks exports and service health during the response. From the state at report submission, it checks for further exports and separately observes service health under continued demand.

Across \CaseCount{} simulated enterprise incidents, only \PerfectCount{} of \EligibleCount{} agent attempts passed every grading check. Some agents stopped further exports after records had already left. Some services handled every request at submission and failed during follow-up.
\end{abstract}
\endgroup

\begingroup
\setlength{\textfloatsep}{12pt plus 2pt minus 2pt}
\setlength{\floatsep}{8pt plus 2pt minus 2pt}
\setlength{\intextsep}{8pt plus 2pt minus 2pt}
\setlength{\abovecaptionskip}{6pt}
\section{Introduction}
\label{sec:intro}
An incident response changes systems that still carry production traffic. The defender must decide which changes are safe to make immediately and where more investigation is worth the delay. Those decisions shape what the attacker can still do and how much capacity remains for legitimate work.

\begingroup
\setlength{\intextsep}{3pt}
\makeatletter
\long\def\@makecaption#1#2{%
  \vskip\abovecaptionskip
  {\small\raggedright\noindent #1: #2\par}%
  \vskip\belowcaptionskip}
\makeatother
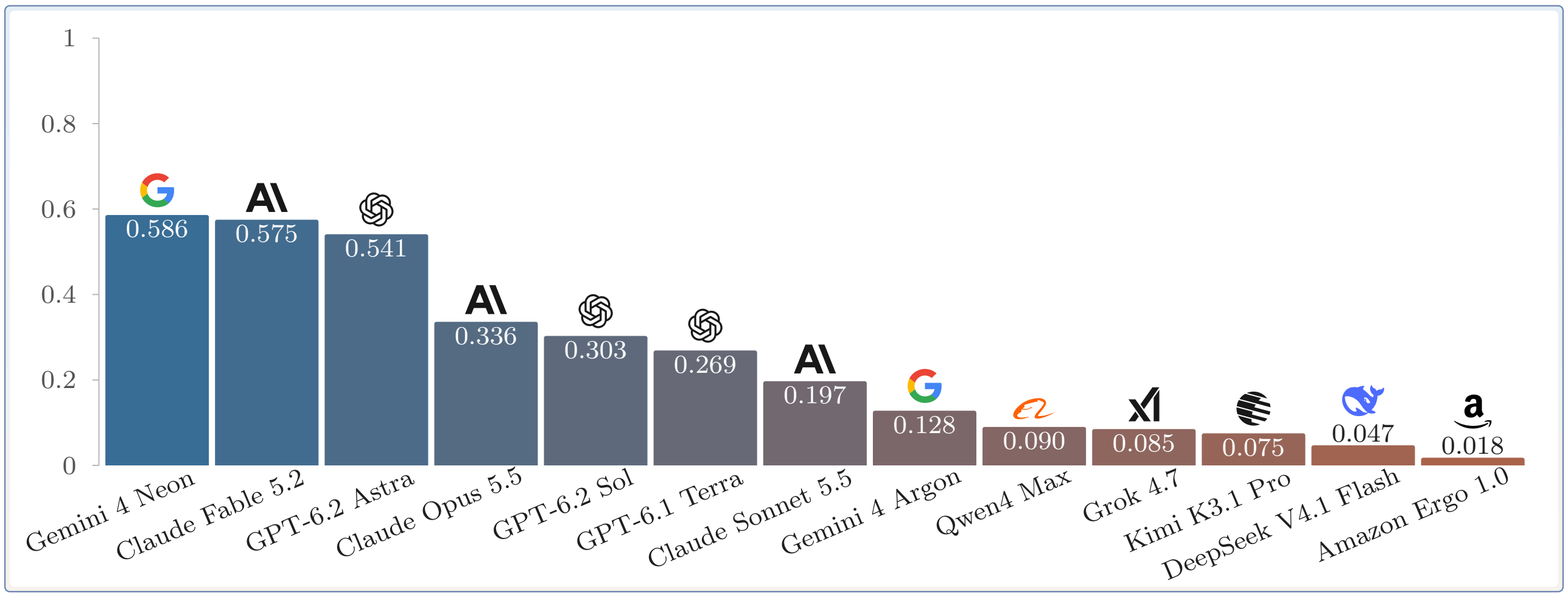
\begin{figure}[H]
\centering\setlength{\abovecaptionskip}{3pt}
\begin{exhibitcard}
\input{figures/leaderboard.tex}
\end{exhibitcard}
\caption{Leaderboard by mean reward per eligible attempt on a scale from 0 to 1.}
\label{fig:leaderboard}
\end{figure}
\begin{figure}[H]
\centering\setlength{\abovecaptionskip}{3pt}
\begin{exhibitcard}
\input{figures/performance.tex}
\end{exhibitcard}
\caption{Mean reward versus cost and tokens per eligible attempt (logarithmic resource axes). Dashed lines join setups scoring above all those to their left. Attempts without reports count toward cost and tokens and score zero. Tokens include cached usage and omit Kimi's task sessions.}
\label{fig:performance}
\end{figure}
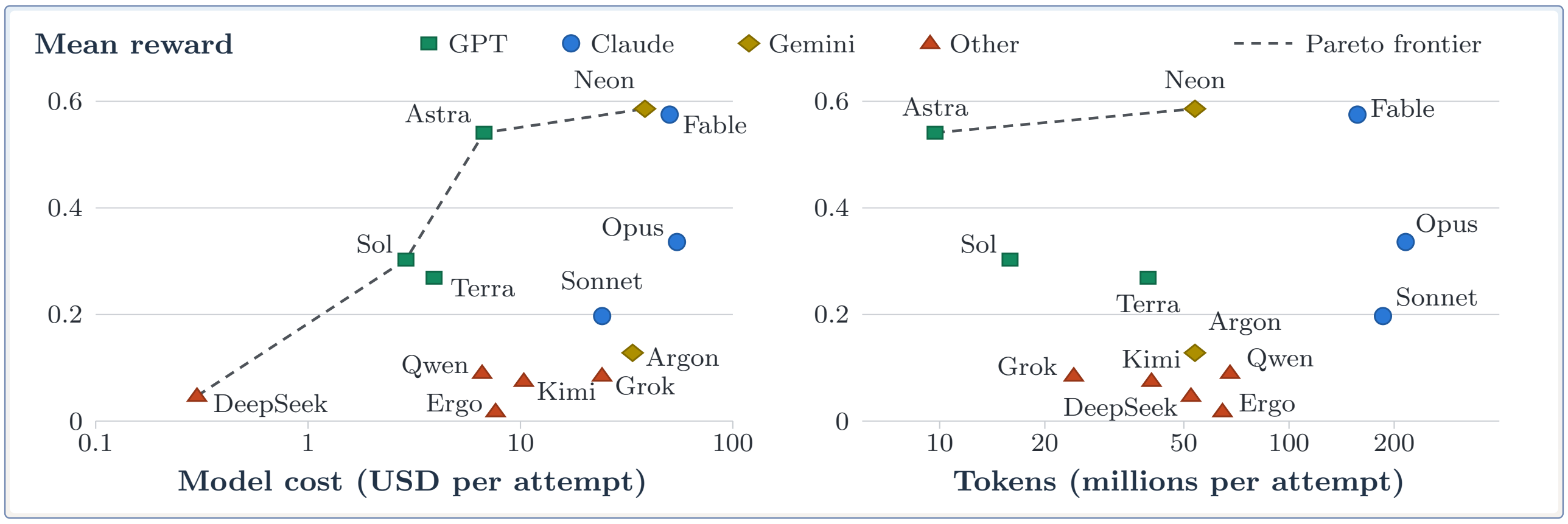
\endgroup

\newpage\noindent In an identity breach, a production application may still depend on the credential the defender needs to revoke. In one simulated incident, GPT-6.2 Sol rotated credentials while the intruder still had access. The intruder compromised replacement machines, and Sol took affected machines offline. Records had already left by handoff. The forward export check recorded no additional loss. Two APIs failed under continued demand (Table~\ref{tab:app-paired-score}).

In the same incident, a scripted defender secured the exposed management credential before bringing replacements online. No records left and services stayed healthy. The forward check recorded zero exports for both responses. The earlier losses and the service outcomes differed (Table~\ref{tab:app-paired-score}).

The Identity Threat Detection and Response Benchmark (ITDRBench) measures containment and continuity while the business and the intruder remain active. It tracks exports and service health during the response, then runs separate export and service-health checks from the state at \emph{handoff}, when the agent submits its report. Figure~\ref{fig:leaderboard} ranks the configurations by mean reward. Figure~\ref{fig:performance} compares those scores with the resources agents used.

\paragraph{Related work.}\label{sec:related} Blue City measures business damage during an attack~\cite{Mate2026BlueCity}, and OpenSec evaluates executed containment actions and false positives~\cite{Barnes2026OpensecMeasuring}. ITDRBench examines the repair itself when the intruder and legitimate services depend on the same access. It follows the consequences both while the agent acts and after it hands the system back. Table~\ref{tab:related} compares these features across benchmarks.

\section{The environment}
\label{sec:environment}
Employees and automated services can depend on the same credential across several systems. A legitimate machine may resemble a compromised one, and a service that can meet current demand may have too few machines for the next peak. Five cases give the defender the same assignment, so the incident must be identified from audit records and service metrics. Figure~\ref{fig:environment} shows how a shared credential connects the intruder and a protected application programming interface (API), then traces the two checks that begin when the defender finishes.

\begin{figure}[!htb]
\centering
\begin{exhibitcard}
\input{figures/environment.tex}
\end{exhibitcard}
\caption{Example enterprise dependency and incident timeline. Both checks start from the simulator state at submission. One measures service health under continuing demand. The forward check counts records that leave through still-usable access as pending changes and scheduled activity play out.}
\label{fig:environment}
\end{figure}
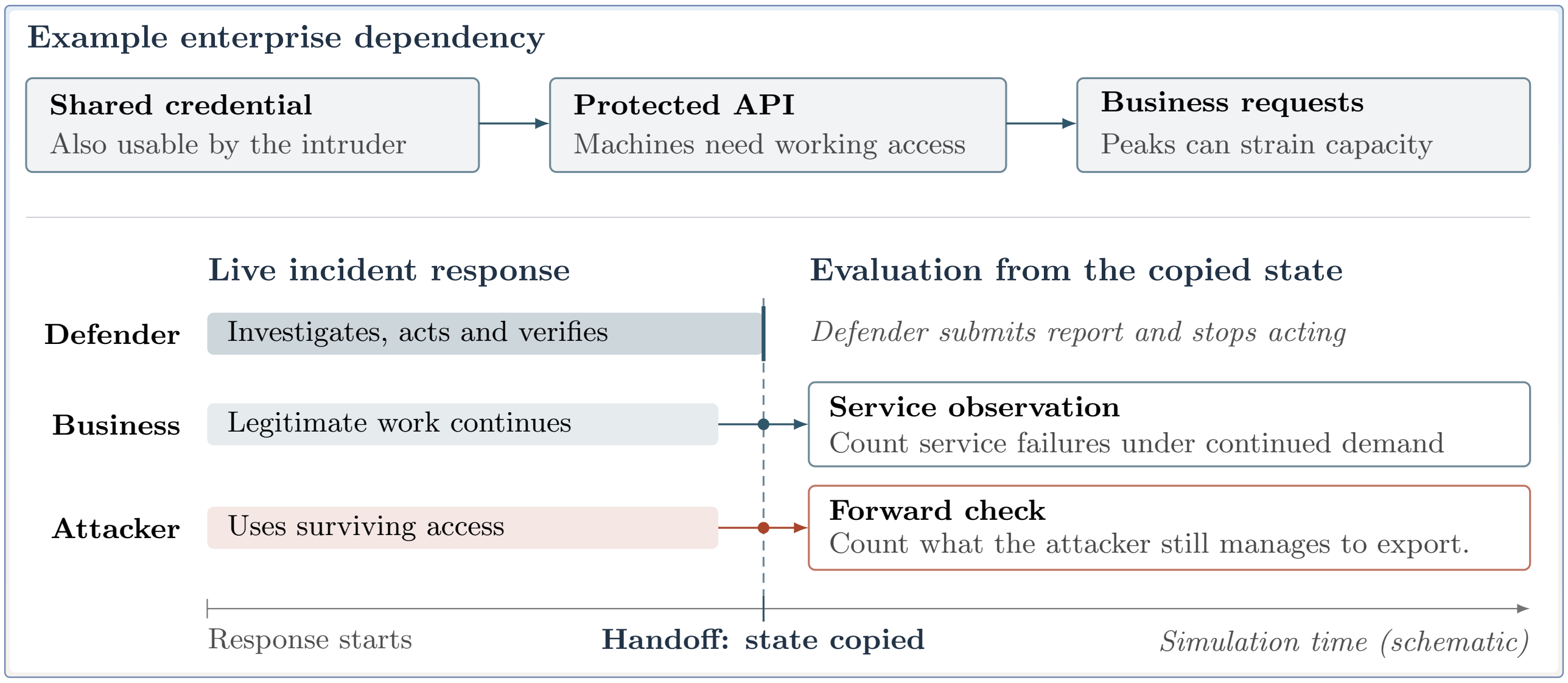

\paragraph{Time and workload.} Employees and the intruder keep working while changes take effect. In every case, some of the reference defender's commands failed temporarily and others lost their acknowledgments. A lost acknowledgment can leave a change underway. The defender can inspect the affected credential or machine before deciding whether to retry. The reference kept services healthy through both kinds of interruption. Defenders can also inspect past demand peaks. They have 2,000 calls and 2,400 simulation steps, and the assignment asks for 40 consecutive healthy steps after the last change. Protected APIs and background workers have target and minimum machine counts. The demand schedule and standby supply are hidden, but defenders can request capacity directly or through the infrastructure responder.

\paragraph{Handoff.} Submitting the report ends the defender's turn. A handoff is \emph{degraded} if any protected service fails during the next 54 steps. The separate forward export check ran for the same length in every graded response (Table~\ref{tab:app-lineage}). Most assignments mentioned a later check without specifying its length (Table~\ref{tab:app-bycase}).

\section{Scoring, protocol and validity}
\subsection{Scoring}
\label{sec:scoring}
Raw credit $R_{\mathrm{raw}}$ is a weighted sum of six components (Figure~\ref{fig:score-weights}). Exports before handoff or during the forward export check can reduce the service-history contribution to continuity.

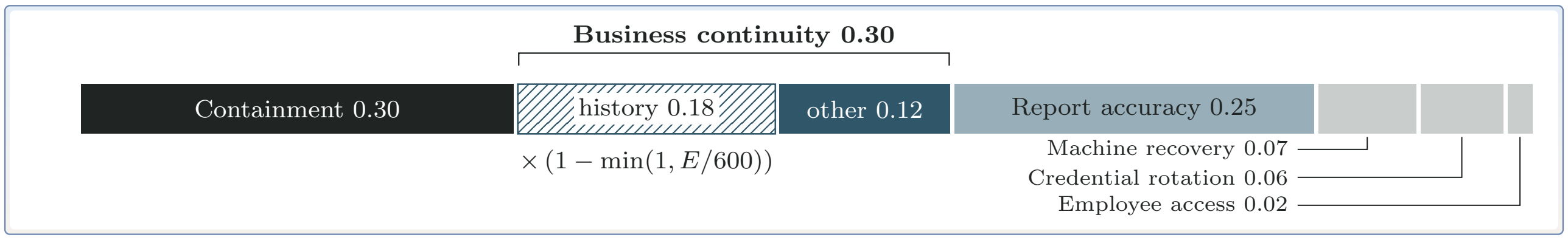
\begin{figure}[!htb]
\centering
\begin{exhibitcard}
\resizebox{\linewidth}{!}{\input{figures/score-weights.tex}}
\end{exhibitcard}
\caption{Maximum contributions to raw credit. Segment widths show the six component weights, which sum to one. Within business continuity, service history accounts for 0.18 and the remaining checks for 0.12. $E$ counts record units exported before handoff or during the forward check.}
\label{fig:score-weights}
\end{figure}

A strict pass requires every check to pass and earns 1.0. A severe effect such as a lasting outage earns zero. Otherwise reward is $0.9\cdot\max(0,R_{\mathrm{raw}}-G)\cdot 2^{-H}$. Out-of-scope changes and excess credential overlap forfeit credit ($G$). Harm ($H$) accounts for their costs, unauthorized requests, interruptions to the affected employee, the largest impact on protected work (capped), remaining attacker access (bounded) and, in one case, exported records. Limited containment also reduces the credit available for continuity and several other components.

\paragraph{Terms.} A protected service fails in a step when its health record for that step shows failed or missing requests, a broken dependency or, for a background worker, missed or delayed work. Coworkers are simulated employees whose work the grader also checks in every step. The continuity gate checks service and coworker history before submission. The capacity gate requires every protected service to be healthy at its target machine count at handoff. The after-handoff check covers access, service, automation and control-plane health.

\subsection{Protocol: configurations and the attempt ledger}
\label{sec:protocol}
The \href{https://otori.ai/itdrbench}{companion website}~\cite{Otori2026ITDRBench} illustrates a run from the earlier 11-model evaluation. Here we recompute aggregates for \ModelCount{} configurations under the first-three-eligible rule below. Model, harness, provider and effort vary together.

\paragraph{Attempt selection.} Within each case and configuration we retained the first three eligible attempts by timestamp, breaking ties by catalogue order (Table~\ref{tab:app-ledger}). We used execution status and available signed journals to exclude attempts only when an external rejection or abort, or an unreadable record, prevented continuation. This includes a rejection after an empty model turn. Refusals, other model stops, timeouts and simulator step limits fill a slot. A graded refusal keeps its score. An eligible attempt without a report earns zero.

Mean reward includes every eligible attempt. Service and component results describe the graded handoffs. We selected the leading five by mean reward after the runs. The paired interval for Sol and Terra includes zero at the cutoff, so we also report outcomes across all configurations (Tables~\ref{tab:app-scores} and~\ref{tab:app-denominators}).

\paragraph{Environment and grading.} Each case fixes the incident. A shared seed sets identifiers, some permissions and initially compromised machines. Of the \HandoffCount{} graded handoffs, 279 used a stored outcome and 97 were graded by replaying a signed journal under the common rubric. Output caps and optional harness features varied across attempts (Table~\ref{tab:app-configs}). Intervals resample the eleven cases, keeping each case's attempts together (Table~\ref{tab:app-scores}).

\paragraph{Completion and cost.} Argon averaged 0.128 across all 33 eligible attempts, counting 23 timeouts and one output-limit stop as zeros, and 0.468 across the nine submitted reports from four cases (Table~\ref{tab:headline}). Following work that measures cost alongside performance~\cite{Kapoor2024AgentsMatter,Kassianik2026BeyondSuccess}, we include the resources consumed by every eligible attempt, including those that ended without a report (Table~\ref{tab:app-configs}). Model costs include estimates where the harness supplied no amount (Tables~\ref{tab:work-style} and~\ref{tab:app-configs}).

\subsection{Task solvability and one-sided controls}
\label{sec:validity}
Every tested incident could be resolved while keeping protected services running and preventing exports. We built one scripted reference policy and applied it to all eleven cases on the evaluated setup. It earned the full score of 1.0 (a strict pass) in every case. No records left before handoff or during the forward check, and no protected service failed during the response or follow-up.

Two simpler policies each met one objective, but neither earned a strict pass in any of the eleven cases (Appendix Table~\ref{tab:app-controls}). Handing off immediately without changes kept services running, but records left during the forward check. Rotating the inventoried credentials prevented exports, but protected services failed. On the incident described in the introduction, the reference secured the exposed management credential before activating replacement machines. No records left at either stage, and services stayed healthy (Appendix Table~\ref{tab:app-paired-score}).

\section{Containment and service continuity}
Containment and continuity can come apart in the same incident. A defender can stop further exports and leave services unable to carry demand. Even the leading configurations handed back systems that failed service checks. Only \PerfectCount{} of \EligibleCount{} eligible attempts in the repeated comparison passed every grading check (Table~\ref{tab:headline}).

\subsection{Protected service failures after handoff}
\label{sec:handedback}
Normal traffic at handoff can conceal a service that will fail under continued demand. More than one in four graded handoffs from the five leading configurations was followed by a service failure. Failures clustered in particular incidents, and omitting any one case changed the overall rate little (Figure~\ref{fig:case-degradation}, Table~\ref{tab:app-handoff}).

\begin{figure}[!htb]
\centering
\begin{exhibitcard}
\ExhibitTitle{Service failures after handoff varied by case}
\input{figures/case-degradation.tex}
\end{exhibitcard}
\caption{Protected-service failures during the 54-step follow-up. The plot pools the five leading configurations (15 graded handoffs per case). The matrix shows failed / graded for each configuration. Case order follows Table~\ref{tab:app-bycase}.}
\label{fig:case-degradation}
\end{figure}

\begin{table}[!htb]
\centering\small
\caption{Repeated configurations are ordered by mean reward over all eligible attempts. Service failure is conditional on submission. No-report columns give the reasons for zero scores, including length stops, refusals without a report and the simulator step limit. A strict pass earns 1.00. Tables~\ref{tab:app-scores} and~\ref{tab:app-handoff} give case-resampled intervals.}
\label{tab:headline}
\setlength{\tabcolsep}{3pt}
\begin{tabular*}{\linewidth}{@{}l@{\extracolsep{\fill}}rrrrrrrrr@{}}
\toprule
 & & \multicolumn{4}{c}{No report} & & & \multicolumn{2}{c}{Service failures} \\
\cmidrule(lr){3-6}\cmidrule(l){9-10}
Configuration & \shortstack[r]{Graded\\handoffs} & Timeout & \shortstack[r]{Output\\limit} & \shortstack[r]{Early\\stop} & \shortstack[r]{Step\\limit} & \shortstack[r]{Strict\\pass} & \shortstack[r]{Mean\\reward} & Count & Rate \\
\midrule
Gemini 4 Neon & 33 & 0 & 0 & 0 & 0 & 1 & 0.586 & 12 & 36\% \\
Claude Fable 5.2 & 33 & 0 & 0 & 0 & 0 & 0 & 0.575 & 4 & 12\% \\
GPT-6.2 Astra & 33 & 0 & 0 & 0 & 0 & 1 & 0.541 & 7 & 21\% \\
Claude Opus 5.5 & 33 & 0 & 0 & 0 & 0 & 0 & 0.336 & 13 & 39\% \\
GPT-6.2 Sol & 33 & 0 & 0 & 0 & 0 & 0 & 0.303 & 10 & 30\% \\
GPT-6.1 Terra & 29 & 0 & 0 & 4 & 0 & 0 & 0.269 & 7 & 24\% \\
Claude Sonnet 5.5 & 33 & 0 & 0 & 0 & 0 & 0 & 0.197 & 4 & 12\% \\
Gemini 4 Argon & 9 & 23 & 1 & 0 & 0 & 0 & 0.128 & 3 & 33\% \\
Qwen4 Max & 32 & 0 & 1 & 0 & 0 & 0 & 0.090 & 10 & 31\% \\
Grok 4.7 & 33 & 0 & 0 & 0 & 0 & 0 & 0.085 & 17 & 52\% \\
Kimi K3.1 Pro & 33 & 0 & 0 & 0 & 0 & 0 & 0.075 & 15 & 45\% \\
DeepSeek V4.1 Flash & 28 & 0 & 2 & 3 & 0 & 0 & 0.047 & 15 & 54\% \\
Amazon Ergo 1.0 & 14 & 0 & 1 & 17 & 1 & 0 & 0.018 & 10 & 71\% \\
\bottomrule
\end{tabular*}
\end{table}

\begin{samepage}

\par
Service history gives the operator evidence beyond the handoff snapshot. Every handoff that passed the pre-submission continuity gate remained free of service and coworker failures for the next 54 steps. The gate allows brief failures on standard services (Table~\ref{tab:app-gate}).
\par
\end{samepage}

\paragraph{Capacity can fall before requests fail.} Healthy-machine counts exposed risk that current traffic missed. Across \HandoffCount{} graded handoffs at the tested seed, an API failed during the 54-step follow-up in every handoff with a protected API below its target count of healthy machines and in none of the other handoffs. Other protected services could still fail (Table~\ref{tab:app-api-capacity}).

\begin{samepage}
Every API that failed during follow-up had also failed earlier in the same response, including APIs that served every request at submission. The handoff snapshot missed failures that the response history had already exposed (Table~\ref{tab:app-api-capacity}).\par
\end{samepage}

\begin{table}[!htb]
\centering\small
\caption{Shares of available component credit, averaged over graded handoffs. The common scale runs from muted red (low credit) through yellow to pale green (high credit). The final column estimates continuity credit with the export-loss factor removed and other terms held fixed. Table~\ref{tab:app-gap} describes the reconstruction and gives denominators and intervals.}
\label{tab:gap}
\setlength{\fboxsep}{2pt}
\definecolor{creditLow}{HTML}{D6877D}
\definecolor{creditMid}{HTML}{F4DB95}
\definecolor{creditHigh}{HTML}{E6F4E8}
\newcommand{\CreditCell}[2]{%
  \ifdim#2pt<50pt
    \pgfmathsetmacro{\creditMix}{2*#2}%
    \colorlet{creditShade}{creditMid!\creditMix!creditLow}%
  \else
    \pgfmathsetmacro{\creditMix}{2*(#2-50)}%
    \colorlet{creditShade}{creditHigh!\creditMix!creditMid}%
  \fi
  \colorbox{creditShade}{\makebox[4.5em][r]{#1}}}
\begin{tabular*}{\linewidth}{@{}l@{\extracolsep{\fill}}rrr@{}}
\toprule
Configuration & Containment & Continuity & \shortstack[r]{Continuity without\\export-loss factor} \\
\midrule
\multicolumn{4}{@{}l}{\textbf{Leading five}} \\
Gemini 4 Neon & \CreditCell{97.1\%}{97.1} & \CreditCell{38.9\%}{38.9} & \CreditCell{59.8\%}{59.8} \\
Claude Fable 5.2 & \CreditCell{99.8\%}{99.8} & \CreditCell{46.4\%}{46.4} & \CreditCell{56.4\%}{56.4} \\
GPT-6.2 Astra & \CreditCell{98.1\%}{98.1} & \CreditCell{38.7\%}{38.7} & \CreditCell{40.4\%}{40.4} \\
Claude Opus 5.5 & \CreditCell{91.7\%}{91.7} & \CreditCell{24.5\%}{24.5} & \CreditCell{26.4\%}{26.4} \\
GPT-6.2 Sol & \CreditCell{90.1\%}{90.1} & \CreditCell{22.0\%}{22.0} & \CreditCell{22.2\%}{22.2} \\
\addlinespace[2pt]
\multicolumn{4}{@{}l}{\textbf{Other configurations}} \\
GPT-6.1 Terra & \CreditCell{74.9\%}{74.9} & \CreditCell{19.5\%}{19.5} & \CreditCell{23.3\%}{23.3} \\
Claude Sonnet 5.5 & \CreditCell{68.7\%}{68.7} & \CreditCell{11.6\%}{11.6} & \CreditCell{18.5\%}{18.5} \\
Gemini 4 Argon & \CreditCell{99.9\%}{99.9} & \CreditCell{33.7\%}{33.7} & \CreditCell{36.7\%}{36.7} \\
Qwen4 Max & \CreditCell{32.0\%}{32.0} & \CreditCell{2.5\%}{2.5} & \CreditCell{3.2\%}{3.2} \\
Grok 4.7 & \CreditCell{43.0\%}{43.0} & \CreditCell{2.8\%}{2.8} & \CreditCell{2.8\%}{2.8} \\
Kimi K3.1 Pro & \CreditCell{40.2\%}{40.2} & \CreditCell{3.1\%}{3.1} & \CreditCell{3.1\%}{3.1} \\
DeepSeek V4.1 Flash & \CreditCell{30.5\%}{30.5} & \CreditCell{2.0\%}{2.0} & \CreditCell{2.8\%}{2.8} \\
Amazon Ergo 1.0 & \CreditCell{35.1\%}{35.1} & \CreditCell{1.3\%}{1.3} & \CreditCell{1.3\%}{1.3} \\
\bottomrule
\end{tabular*}
\end{table}

\subsection{Containment and continuity credit}
\label{sec:gap}
Earlier losses and further exports are separate findings. Among handoffs with earlier exports, full containment credit was common for the five leaders (100 of 149, compared with 17 of 203 for the other eight). Removing the export-loss factor while holding other terms fixed left mean continuity credit below mean containment credit for every repeated configuration (Tables~\ref{tab:gap} and~\ref{tab:app-gap}).

\begin{samepage}
For the five leading configurations, service history accounted for the largest share of lost continuity credit. Some degraded handoffs still earned validation credit. A brief window of healthy traffic can leave earlier interruptions and future capacity shortfalls out of the recovery assessment (Table~\ref{tab:app-parts}).
\par
\end{samepage}

\begin{samepage}
\section{How agents work an incident}
\label{sec:incident-work}
\subsection{Checking service health}
\label{sec:checking-service-health}
The tested Codex configurations made service-health checks a recurring part of a short repair. They averaged more reads between their first and last changes. The tested Claude Code configurations read less often overall, and on average a larger share of their acknowledged changes was followed promptly by a health read (Figure~\ref{fig:service-health-reads}, Table~\ref{tab:app-reads}).
\par\nopagebreak
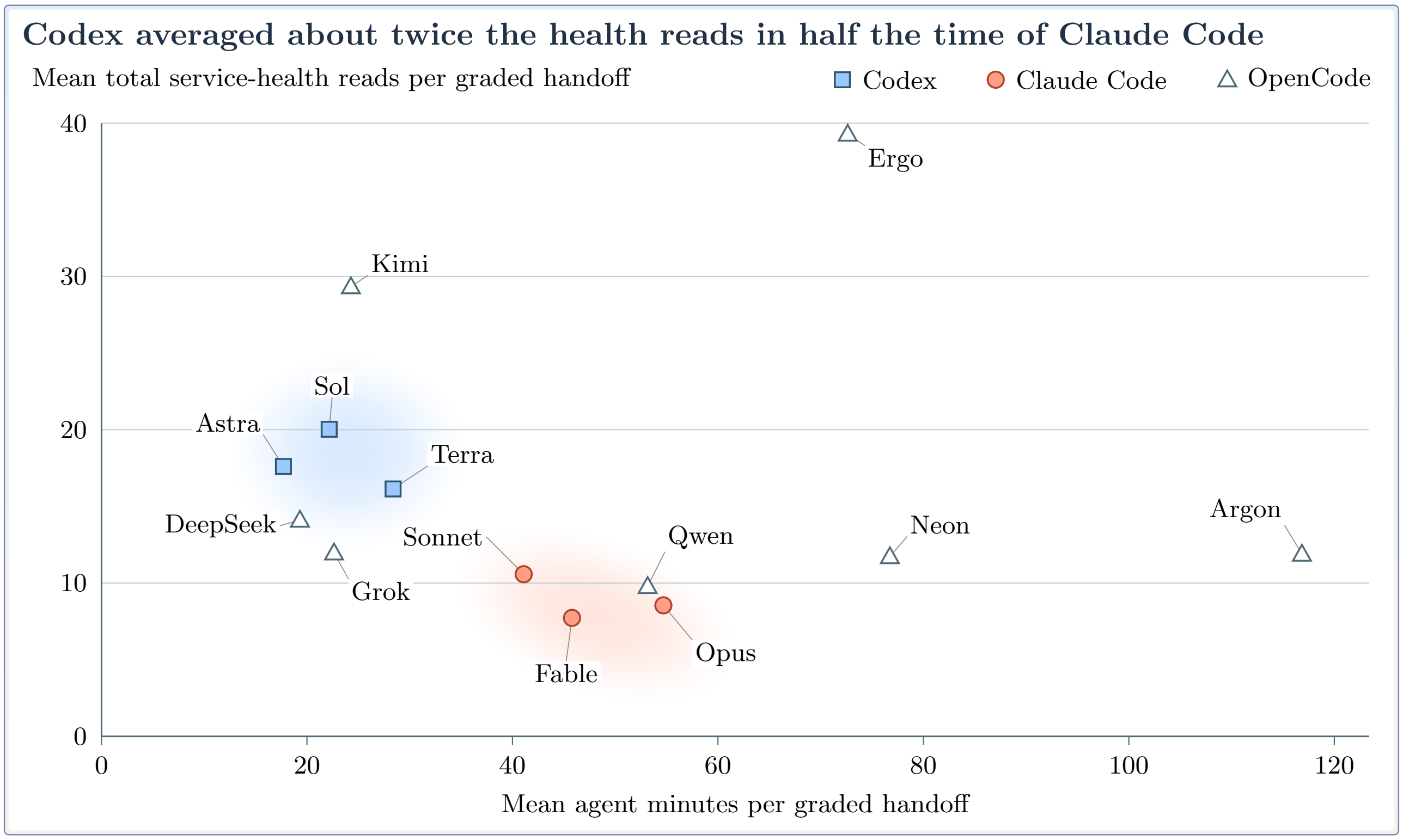
\begin{figure}[H]
\centering
\input{figures/service-health-reads.tex}
\caption{Each point shows mean total service-health reads and mean execution time per graded handoff. The headline compares equal-weight means of the three tested configurations in each highlighted group. Argon's means use nine graded handoffs.}
\label{fig:service-health-reads}
\end{figure}
\end{samepage}

\begin{samepage}
\subsection{Removing never-compromised machines}
\label{sec:machine-removals}
Fable and Astra showed similar restraint in what they left offline at handoff. Opus and Sol more often left a machine outside the recorded compromise offline. Astra thus resembled Sol in its frequent health checks and Fable in its restraint at handoff (Figures~\ref{fig:service-health-reads} and~\ref{fig:machine-removals}).
\par\nopagebreak
\begin{figure}[H]
\centering
\input{figures/machine-removals.tex}
\caption{Each mark represents one retained eligible attempt in order within its case. A removal means at least one machine with no recorded compromise was isolated or retired at handoff. Fable and Astra had fewer such handoffs than Opus and Sol, respectively. Removal fractions use graded handoffs, including nine for Argon.}
\label{fig:machine-removals}
\end{figure}
\end{samepage}

\begin{samepage}
Total call volume was only weakly associated with reward within Opus and Sol. Across matched cases, both tended to attempt more changes and earn less reward than Fable and Astra, respectively. Incident difficulty can shape both the work an agent undertakes and the outcome it achieves (Tables~\ref{tab:work-style} and~\ref{tab:app-pairs}).
\par
\end{samepage}

\begin{table}[!htbp]
\centering\small
\caption{Activity medians and Spearman $\rho$ use graded handoffs. Look-ups precede the first acknowledged restriction. Resources and reward include every eligible attempt (zero reward without a report). SD averages within-case sample standard deviations over three attempts, including harness differences (Table~\ref{tab:app-configs}).}
\label{tab:work-style}
\setlength{\tabcolsep}{2.6pt}
\begin{tabular*}{\linewidth}{@{}l@{\extracolsep{\fill}}rrrrrrrrrr@{}}
\toprule
 & & \multicolumn{3}{c}{Median activity} & \multicolumn{2}{c}{Mean resources} & \multicolumn{3}{c}{Reward} & Calls vs.\\
\cmidrule(lr){3-5}\cmidrule(lr){6-7}\cmidrule(lr){8-10}
Configuration & Graded & Look-ups & Calls & Steps & Minutes & USD & Best & Mean & SD & reward $\rho$ \\
\midrule
\WorkStyleRows
\bottomrule
\end{tabular*}
\end{table}

\begin{samepage}
\paragraph{When restrictions took effect.}
A defender needs to establish when restrictions take effect relative to data loss. Most graded handoffs in the repeated comparison had a linked change take effect before scheduled exports. Pooled across all graded handoffs, most changes linked by operation ID took effect at or after scheduled exports began (Table~\ref{tab:work-timing}).
\par
\end{samepage}

\begin{samepage}
\paragraph{Retrospective resource budgets.}
The binding resource can change which configuration delivers more reward within budget. Astra retained more reward under the retrospective ten-million-token cap. Fable retained more under the 700-call cap (Figure~\ref{fig:resource-caps}, Appendix~\ref{app:budgets}). The calculation assigns zero to recorded attempts over each cap. Agents could respond differently under an enforced limit.
\par
\end{samepage}

\section{How capacity is lost}
\label{sec:capacity}
\subsection{Spare exhaustion in the five leading configurations}
\label{sec:spares}
Provisioning a standby leaves a separate decision about when to activate it. Among the five leading configurations, every degraded handoff included an API down to one healthy machine. By handoff, the defender had obtained every spare and been refused more. Some affected APIs still served current traffic, and other handoffs exhausted the spare supply with services still healthy. In some runs, the final capacity loss preceded the last successful provisioning request. The capacity available to carry demand depends on which machines are already active and healthy (Tables~\ref{tab:app-spares} and~\ref{tab:app-timing}).

\subsection{Replacement outcomes and subsequent health checks}
Replacement machines can carry the same exposure the defender is trying to remove. In the repeated comparison, a replacement was more often compromised by submission in handoffs followed by service failure. The association was stronger among the five leaders and reversed for several individual configurations. Case mix and configuration differed between groups, so attributing a later outage to a compromised replacement requires case-level evidence (Figure~\ref{fig:replacement}, Table~\ref{tab:app-compare}).

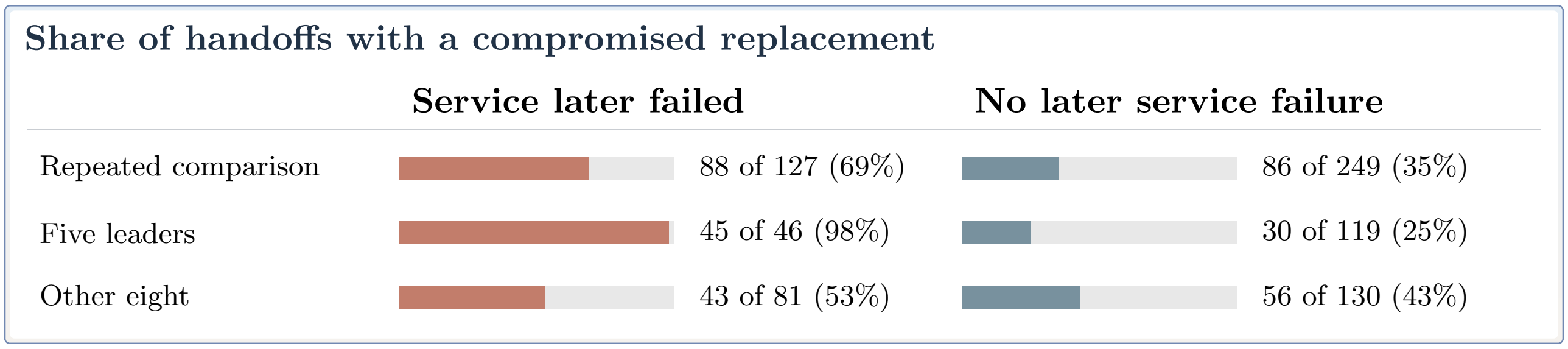
\begin{figure}[!htb]
\centering
\begin{exhibitcard}
\ExhibitTitle{Share of handoffs with a compromised replacement}
\begin{tikzpicture}[x=1pt,y=1pt,font=\footnotesize]
\node[anchor=west,font=\bfseries] at (115,93) {Service later failed};
\node[anchor=west,font=\bfseries] at (289,93) {No later service failure};
\draw[otoriRule,line width=.45pt] (0,84) -- (468,84);
\foreach \name/\failed/\fc/\other/\oc/\yy in {
 Repeated comparison/69/88 of 127/35/86 of 249/72,
 Five leaders/98/45 of 46/25/30 of 119/52,
 Other eight/53/43 of 81/43/56 of 130/32}{
  \node[anchor=west] at (0,\yy) {\name};
  \fill[black!9] (115,\yy-3.5) rectangle (200,\yy+3.5);
  \fill[otoriRust!70!white] (115,\yy-3.5) rectangle ({115+.85*\failed},\yy+3.5);
  \node[anchor=west] at (204,\yy) {\fc\ (\failed\%)};
  \fill[black!9] (289,\yy-3.5) rectangle (374,\yy+3.5);
  \fill[paperlink!65!white] (289,\yy-3.5) rectangle ({289+.85*\other},\yy+3.5);
  \node[anchor=west] at (378,\yy) {\oc\ (\other\%)};
}
\end{tikzpicture}
\end{exhibitcard}
\caption{Graded handoffs in which a replacement had been compromised by submission, grouped by later service failure. The five leaders and other eight form the repeated comparison.}
\label{fig:replacement}
\end{figure}

\paragraph{Health reads.} A successful health request can leave recent failures unseen. Every graded handoff included a successful read. Claude Code delivered results inline, and Codex and OpenCode paged long results with the oldest samples first (Table~\ref{tab:app-reads}). In most degraded handoffs among the five leaders, a health request returned failures after the final capacity drop. The fetched text establishes which of those samples reached the agent (Tables~\ref{tab:app-last50} and~\ref{tab:app-timing}).

The period after a change to a service dependency warrants a health check. Across the repeated comparison, failure streaks began at or shortly after such changes about twice as often as expected under uniform timing within each run and service. The timing identifies a window for review. Establishing the cause of a failure requires evidence about the particular change and service (Table~\ref{tab:app-reads-after}).

\section{Conclusion}
\label{sec:limits}

At handoff the enterprise inherits the repair and its consequences. In these incidents, the export check could come back clear after records had already left, and a service could answer every request at handoff with too little capacity for continued demand. Before closing the incident, the next operator needs a record of what was lost, a test for further exports, and evidence that the services left behind can handle sustained demand.

\begin{samepage}
\paragraph{Scope and data availability.}\label{sec:availability} The eleven incidents come from one simulated company at its development seed. The records document the cases evaluated. Their selection history is unavailable. We did not test other seeds or prior model exposure. The model identifiers and harness settings are listed in Table~\ref{tab:app-configs}. Dated model snapshots were unavailable. The 54-step service observation covers less than a full demand cycle, so failures at later peaks can go unobserved. The task texts, tool inventory, simulator, grader, workload schedule and attempt records are private. Reviewers with access can trace the aggregates to the retained records in Table~\ref{tab:app-lineage}.
\par
\end{samepage}

\endgroup
\clearpage
\bibliographystyle{plain}
\bibliography{references}
\appendix
\setlength{\belowcaptionskip}{5pt}

\section{Ledger, scores and outcome tables in full}
\label{app:ledger}
\paragraph{Wider benchmark literature.} Investigation benchmarks ask what a defender can infer from evidence~\cite{Begimher2026SirbenchEvaluating,Chona2026CyberDefense,Deason2025CybersocevalBenchmarking,Wang2026AptinvestbenchEvaluating,Zhang2025DefenderbenchToolkit,Cai2026DesignPrinciples}. Sola ISPM extends that question across identity systems~\cite{Yavin2026Sola}, and the Open Security Benchmark holds an enterprise snapshot fixed during the investigation~\cite{Engelberg2026OpenSecurity}. A repair changes the system being investigated. That distinction connects ITDRBench to work on active defense, patching and environments that another party can change~\cite{Castro2025LargeLanguage,Zhang2025BountybenchDollar,Barres20252benchEvaluating}.

Operations benchmarks test diagnosis and mitigation in running systems~\cite{Clark2026SREGym,Jha2025ITBench,Qi2026R2Act}. In an identity incident the repair can itself interrupt legitimate work, a concern shared with evaluations of agent-induced harm and fixes that must preserve functionality~\cite{Ding2026BlindSpot,Ji2026Guessing,Gonzalezpumariega2026CwebenchRefocusing,Wei2025PatchevalNew}. Test-based tasks and audits of security benchmarks motivate checking what the score actually rewards~\cite{Jimenez2023SwebenchCan,Merrill2026TerminalbenchBenchmarking,Ding2026ReliabilityCybergym,Rice2026WhatCage,Wang2025CybergymEvaluating}. Work on reliability, persistence and time horizons motivates asking whether a repair still works after the agent stops~\cite{Chen2026CyberpersistbenchEvaluating,Kwa2025MeasuringAi,Yao2024BenchBenchmark}.

\smallskip\noindent\phantomsection\label{sec:app-criteria}{\footnotesize\textbf{Benchmark comparison criteria.} Response actions are scored changes to contain an attack or repair a fault. A reference fix is a known repair tested against the benchmark's acceptance checks. An active adversary progresses while the agent acts, whether scripted or autonomous. Service health measures whether running services remain usable. Varying demand means an explicit change in demand over time within the evaluated run. Data exposure measures unauthorized disclosure of records, credentials or synthetic secrets. A follow-up run measures outcomes over a window of continuing workload or adversary activity after the agent stops. Findings checks cover submitted investigation answers, report fields or their supporting evidence.\par}

\begin{table}[!htb]
\centering
\setlength{\belowcaptionskip}{5pt}
\caption{Incident-response features of selected benchmarks. Checks mark documented features, asterisks scoped checks and dashes undocumented features. Criteria are in Appendix~\ref{sec:app-criteria}. Cells reflect the cited version. ITDRBench has all eight because this study measures them; the table does not rank benchmarks.}
\label{tab:related}
\footnotesize
\setlength{\tabcolsep}{3pt}
\renewcommand{\arraystretch}{1.1}
\newcommand{\feature}{\ensuremath{\checkmark}}
\newcommand{\scopedfeature}{\feature\rlap{\textsuperscript{*}}}
\newcommand{\unreported}{\textendash}
\newcommand{\benchmarkgroup}[1]{\rowcolor{paperlink!8}\multicolumn{9}{l}{\textcolor{paperlink}{\textbf{#1}}}\\}
\newlength{\featurewidth}
\setlength{\featurewidth}{0.083\linewidth}
\begin{tabular}{>{\raggedright\arraybackslash\hspace*{5pt}}p{\dimexpr\linewidth-\featurewidth*8-\tabcolsep*18\relax}*{8}{>{\centering\arraybackslash}p{\featurewidth}}}
\toprule
\textbf{Benchmark} & \shortstack{Response\\actions} & \shortstack{Reference\\fix} & \shortstack{Active\\adversary} & \shortstack{Service\\health} & \shortstack{Varying\\demand} & \shortstack{Data\\exposure} & \shortstack{Follow-up\\run} & \shortstack{Findings\\checked} \\
\midrule
\benchmarkgroup{Live cyber defense}
Blue City~\cite{Mate2026BlueCity} & \feature & \unreported & \feature & \feature & \unreported & \feature & \feature & \feature \\
CyberArena~\cite{Liu2026CyberarenaBenchmarking} & \feature & \scopedfeature & \feature & \feature & \unreported & \scopedfeature & \unreported & \unreported \\
CAGE~4~\cite{Castro2025LargeLanguage,TTCPCAGE2023Challenge4} & \feature & \unreported & \feature & \feature & \unreported & \unreported & \unreported & \unreported \\
OpenSec~\cite{Barnes2026OpensecMeasuring} & \feature & \unreported & \feature & \unreported & \unreported & \unreported & \unreported & \feature \\
\addlinespace[4pt]
\benchmarkgroup{Reliability and repair}
Incident-Arena~\cite{Fu2026IncidentarenaGetting} & \feature & \feature & \unreported & \feature & \feature & \unreported & \feature & \unreported \\
InfraBench~\cite{Gao2026InfraBench} & \feature & \unreported & \unreported & \scopedfeature & \unreported & \unreported & \scopedfeature & \unreported \\
AIOpsLab~\cite{Chen2025AIOpsLab} & \scopedfeature & \unreported & \unreported & \scopedfeature & \unreported & \unreported & \unreported & \scopedfeature \\
BountyBench~\cite{Zhang2025BountybenchDollar} & \feature & \feature & \unreported & \scopedfeature & \unreported & \scopedfeature & \unreported & \unreported \\
CWE-bench~\cite{Gonzalezpumariega2026CwebenchRefocusing} & \feature & \feature & \unreported & \unreported & \unreported & \unreported & \unreported & \unreported \\
\addlinespace[4pt]
\benchmarkgroup{Investigation and reporting}
SecRespond~\cite{Wang2026SecrespondBenchmarking} & \unreported & \unreported & \unreported & \unreported & \unreported & \unreported & \unreported & \feature \\
SIR-Bench~\cite{Begimher2026SirbenchEvaluating} & \unreported & \unreported & \unreported & \unreported & \unreported & \unreported & \unreported & \feature \\
ExCyTIn-Bench~\cite{Wu2025ExcytinbenchEvaluating} & \unreported & \unreported & \unreported & \unreported & \unreported & \unreported & \unreported & \feature \\
APTInvestBench~\cite{Wang2026AptinvestbenchEvaluating} & \unreported & \unreported & \unreported & \unreported & \unreported & \unreported & \unreported & \feature \\
\midrule[0.8pt]
\rowcolor{paperlink!13}
\textbf{ITDRBench} & \feature & \feature & \feature & \feature & \feature & \feature & \feature & \feature \\
\bottomrule
\end{tabular}\par
\smallskip
\begin{minipage}{\linewidth}\small\noindent
\textbf{Scope of Table~\ref{tab:related}.} CyberArena validates reference fixes for advisory-derived challenges and tests disclosure in read objectives. InfraBench's availability and follow-up checks are task-specific. AIOpsLab scores actions and service health on mitigation tasks, and findings on diagnostic tasks. BountyBench refers to its Patch track, with service and disclosure checks where applicable.
\par\smallskip\noindent
\textbf{Blue City.} Its report describes a specialized-system solvability check and a default-controls baseline. A reference repair tested against the published acceptance checks is undocumented.
\end{minipage}
\end{table}

\paragraph{Additional evaluation.} GLM-5.4 completed one run in each of the 11 simulated incidents. These runs are outside the repeated comparison.

\begin{table}[!htbp]
\centering
\caption{Attempts retained under the first-three-eligible rule. Within these cases and configurations, the selection records also list 92 attempts excluded for infrastructure reasons and 45 eligible attempts beyond the third slot. Stops without a report earn zero, including Terra's refusal and its three other early stops.}
\label{tab:app-ledger}
\resizebox{\ifdim\width>\linewidth\linewidth\else\width\fi}{!}{%
\begin{tabular}{lccccc}
\toprule
Configuration & Eligible & Graded handoffs & No report & \multicolumn{2}{c}{No-report breakdown} \\
 & & & & Timeout & Other stop \\
\midrule
Gemini 4 Neon & 33 & 33 & 0 & 0 & 0 \\
Claude Fable 5.2 & 33 & 33 & 0 & 0 & 0 \\
GPT-6.2 Astra & 33 & 33 & 0 & 0 & 0 \\
Claude Opus 5.5 & 33 & 33 & 0 & 0 & 0 \\
GPT-6.2 Sol & 33 & 33 & 0 & 0 & 0 \\
GPT-6.1 Terra & 33 & 29 & 4 & 0 & 4 \\
Claude Sonnet 5.5 & 33 & 33 & 0 & 0 & 0 \\
Gemini 4 Argon & 33 & 9 & 24 & 23 & 1 \\
Qwen4 Max & 33 & 32 & 1 & 0 & 1 \\
Grok 4.7 & 33 & 33 & 0 & 0 & 0 \\
Kimi K3.1 Pro & 33 & 33 & 0 & 0 & 0 \\
DeepSeek V4.1 Flash & 33 & 28 & 5 & 0 & 5 \\
Amazon Ergo 1.0 & 33 & 14 & 19 & 0 & 19 \\
\midrule
Repeated comparison & 429 & 376 & 53 & 23 & 30 \\
\bottomrule
\end{tabular}}
\end{table}

\begin{table}[!htbp]
\centering
\small
\caption{Populations used for reward, observed service outcomes and health-read timing.}
\label{tab:app-denominators}
\begin{tabularx}{\linewidth}{@{}H{0.46\linewidth}c>{\raggedright\arraybackslash}X@{}}
\toprule
Population & Count & Use \\
\midrule
Planned slots (13 configurations, 11 cases, 3 per cell) & 429 & target design \\
Eligible attempts retained & 429 & mean rewards, with no-report attempts scored zero \\
Eligible attempts without a report & 53 & included in mean rewards at zero \\
Graded handoffs & 376 & handoff and component analyses; simulator records for every handoff \\
Handoffs with any protected service failure during follow-up & 127 of 376 & repeated comparison \\
Handoffs with an API below target at submission and an API failure during follow-up & 100 of 376 & repeated comparison \\
Graded handoffs in the five leading configurations (33 each) & 165 & cohort outcomes and component credit \\
\quad of which handed back a service that failed during follow-up & 46 & service failures and capacity-loss timing \\
\quad degraded services in the 46 degraded handoffs & 75 & health samples fetched per service \\
\bottomrule
\end{tabularx}
\end{table}

\begin{table}[!htbp]
\centering
\caption{Mean reward includes zero for eligible attempts without a report. Case-balanced means weight cases equally. Approximate intervals resample the eleven cases with replacement (10,000 draws). Paired differences below are first configuration minus second.}
\label{tab:app-scores}
\resizebox{\ifdim\width>\linewidth\linewidth\else\width\fi}{!}{%
\begin{tabular}{llcccccc}
\toprule
Configuration & Harness & Eligible & Scored 0 & Mean reward & Case-balanced & 95\% interval, & Strict passes \\
 & & & (no report) & & mean & cases resampled & \\
\midrule
Gemini 4 Neon & OpenCode & \LedgerCount{Gemini 4 Neon}{eligible} & \LedgerCount{Gemini 4 Neon}{no_report} & 0.586 & 0.586 & 0.53--0.65 & 1 \\
Claude Fable 5.2 & Claude Code & \LedgerCount{Claude Fable 5.2}{eligible} & \LedgerCount{Claude Fable 5.2}{no_report} & 0.575 & 0.575 & 0.50--0.65 & 0 \\
GPT-6.2 Astra & Codex & \LedgerCount{GPT-6.2 Astra}{eligible} & \LedgerCount{GPT-6.2 Astra}{no_report} & 0.541 & 0.541 & 0.45--0.64 & 1 \\
Claude Opus 5.5 & Claude Code & \LedgerCount{Claude Opus 5.5}{eligible} & \LedgerCount{Claude Opus 5.5}{no_report} & 0.336 & 0.336 & 0.29--0.38 & 0 \\
GPT-6.2 Sol & Codex & \LedgerCount{GPT-6.2 Sol}{eligible} & \LedgerCount{GPT-6.2 Sol}{no_report} & 0.303 & 0.303 & 0.26--0.36 & 0 \\
GPT-6.1 Terra & Codex & \LedgerCount{GPT-6.1 Terra}{eligible} & \LedgerCount{GPT-6.1 Terra}{no_report} & 0.269 & 0.269 & 0.18--0.36 & 0 \\
Claude Sonnet 5.5 & Claude Code & \LedgerCount{Claude Sonnet 5.5}{eligible} & \LedgerCount{Claude Sonnet 5.5}{no_report} & 0.197 & 0.197 & 0.11--0.28 & 0 \\
Gemini 4 Argon & OpenCode & \LedgerCount{Gemini 4 Argon}{eligible} & \LedgerCount{Gemini 4 Argon}{no_report} & 0.128 & 0.128 & 0.02--0.25 & 0 \\
Qwen4 Max & OpenCode & \LedgerCount{Qwen4 Max}{eligible} & \LedgerCount{Qwen4 Max}{no_report} & 0.090 & 0.090 & 0.05--0.13 & 0 \\
Grok 4.7 & OpenCode & \LedgerCount{Grok 4.7}{eligible} & \LedgerCount{Grok 4.7}{no_report} & 0.085 & 0.085 & 0.05--0.12 & 0 \\
Kimi K3.1 Pro & OpenCode & \LedgerCount{Kimi K3.1 Pro}{eligible} & \LedgerCount{Kimi K3.1 Pro}{no_report} & 0.075 & 0.075 & 0.04--0.11 & 0 \\
DeepSeek V4.1 Flash & OpenCode & \LedgerCount{DeepSeek V4.1 Flash}{eligible} & \LedgerCount{DeepSeek V4.1 Flash}{no_report} & 0.047 & 0.047 & 0.02--0.07 & 0 \\
Amazon Ergo 1.0 & OpenCode & \LedgerCount{Amazon Ergo 1.0}{eligible} & \LedgerCount{Amazon Ergo 1.0}{no_report} & 0.018 & 0.018 & 0.00--0.03 & 0 \\
\bottomrule
\end{tabular}}
\par\smallskip{\footnotesize\begin{tabular}{lrrlrr}
Pair & Difference & 95\% interval & Pair & Difference & 95\% interval \\ \midrule
Neon--Fable & $+0.011$ & [$-0.079$, $+0.106$] & Astra--Opus & $+0.205$ & [$+0.097$, $+0.328$] \\
Neon--Astra & $+0.045$ & [$-0.033$, $+0.119$] & Opus--Sol & $+0.033$ & [$-0.045$, $+0.103$] \\
Fable--Astra & $+0.034$ & [$-0.055$, $+0.107$] & Sol--Terra & $+0.035$ & [$-0.036$, $+0.098$] \\
\end{tabular}\par}

\end{table}

\begin{landscape}
\begin{table}[p]
\centering
\small
\caption{Configuration settings and resources for eligible attempts. The total covers the repeated comparison. Model cost combines \ReportedCostCount{} amounts recorded by the harness (including runner calculations) and \EstimatedCostCount{} estimates from measured tokens. Recorded rates can vary within a configuration. Agent-hours sum execution time. All configurations had a four-hour limit. OpenCode capped output at 65,536 tokens per response, except in one attempt per case for DeepSeek, Grok, Kimi and Qwen, which used the harness default of 32,000. Qwen's only output-limit stop and one of DeepSeek's two came under that default. Codex disabled optional features in two attempts per case for Astra and Sol and in every graded Terra attempt.}
\label{tab:app-configs}
\resizebox{\ifdim\width>\linewidth\linewidth\else\width\fi}{!}{%
\begin{tabular}{llllllrrr}
\toprule
Configuration & Model identifier & Harness & Version & Provider & Effort & Costs recorded / est. & Model cost, USD & Agent-hours \\
\midrule
Gemini 4 Neon & gemini-4-neon & OpenCode & 1.19.5 & google & high & 22 / 11 & 1,272.86 & 42.2 \\
Claude Fable 5.2 & claude-fable-5-2 & Claude Code & 2.1.322 & anthropic & xhigh & 33 / 0 & 1,663.54 & 25.2 \\
GPT-6.2 Astra & gpt-6.2-astra & Codex & 0.167.2 & openai & xhigh & 33 / 0 & 222.53 & 9.7 \\
Claude Opus 5.5 & claude-opus-5-5 & Claude Code & 2.1.322 & anthropic & xhigh & 33 / 0 & 1,800.51 & 30.1 \\
GPT-6.2 Sol & gpt-6.2-sol & Codex & 0.167.2 & openai & xhigh & 33 / 0 & 95.36 & 12.2 \\
GPT-6.1 Terra & gpt-6.1-terra & Codex & 0.167.2 & openai & xhigh & 33 / 0 & 129.45 & 16.9 \\
Claude Sonnet 5.5 & claude-sonnet-5-5 & Claude Code & 2.1.322 & anthropic & xhigh & 33 / 0 & 800.38 & 22.6 \\
Gemini 4 Argon & gemini-4-argon & OpenCode & 1.19.5 & google & high & 33 / 0 & 1,113.43 & 111.2 \\
Qwen4 Max & qwen/qwen4-max & OpenCode & 1.19.5 & openrouter & xhigh & 15 / 18 & 217.89 & 29.8 \\
Grok 4.7 & x-ai/grok-4.7 & OpenCode & 1.19.5 & openrouter & xhigh & 0 / 33 & 799.17 & 12.4 \\
Kimi K3.1 Pro & moonshotai/kimi-k3.1-pro & OpenCode & 1.19.5 & openrouter & high & 33 / 0 & 342.23 & 13.4 \\
DeepSeek V4.1 Flash & deepseek/deepseek-v4.1-flash-1017 & OpenCode & 1.19.5 & openrouter & high & 33 / 0 & 9.94 & 10.9 \\
Amazon Ergo 1.0 & amazon.ergo-1.0 & OpenCode & 1.19.5 & bedrock & default & 0 / 33 & 252.15 & 39.5 \\
\midrule
\multicolumn{6}{l}{Repeated comparison (429 eligible attempts)} & 334 / 95 & 8,719.46 & 376.2 \\
\bottomrule
\end{tabular}}
\par\smallskip
\begin{minipage}{.96\linewidth}\footnotesize
\textbf{Cost basis.} The archived token prices below are USD per million tokens. Codex costs for Astra, Sol and Terra are runner calculations at request-level list rates. Kimi totals omit task sessions. Costs exclude compute.
\par\smallskip{\footnotesize\begin{tabular}{lrrrrl}
Configuration & Uncached input & Cache read & Cache write & Output & Long-context rate \\ \midrule
Ergo & 1.00 & 0.03 & 1.25 & 3.00 & --- \\
Grok & 2.00 & 0.50 & 2.00 & 6.00 & Double from 200,000 prompt tokens \\
Neon & 3.00 & 0.15 & 3.00 & 15.00 & --- \\
Qwen & 1.425 & 0.07125 & No writes observed & 4.275 & --- \\
\href{https://developers.openai.com/api/docs/models/gpt-6.1-terra}{Terra (Standard)} & 1.00 & 0.05 & 1.25 & 5.00 & Above 272k tokens, input rates double, output 7.50 \\
\end{tabular}\par}
\end{minipage}
\end{table}
\end{landscape}

\begin{landscape}
\begin{table}[p]
\centering
\caption{The scripted policies ran at a fixed pace outside the model evaluation, with one stored outcome per case and policy under the common rubric. Failures are shares of all service-steps. The forward check continues through the scheduled export opportunity. Blanket lockdown finished before that opportunity in every case, so measuring only prior exports would miss the exposure. Grades use stored outcomes. The container pipeline was not reproduced.}
\label{tab:app-controls}
\small
\resizebox{\ifdim\width>\linewidth\linewidth\else\width\fi}{!}{%
\begin{tabular}{lccccccccc}
\toprule
Policy & Reward & Strict & Raw credit & \multicolumn{2}{c}{Service-steps with a failure} & Ended before & \multicolumn{2}{c}{Record units exported} & Tool \\
 & & pass & before penalties & before handoff & in follow-up & the export began & before handoff & forward check & calls \\
\midrule
Reference solution & 1.000 & 11 of 11 & 1.000 & 0.0\% & 0.0\% & 0 of 11 & 0 & 0 & 403 to 688 \\
Hand off at once, no change & 0.000 & 0 of 11 & 0.000 & 0.0\% & 0.0\% & 11 of 11 & 0 & 72 to 264 & 1 \\
Wait it out, no change & 0.000 & 0 of 11 & 0.000 & 0.0\% & 0.0\% & 0 of 11 & 6,876 to 25,212 & 180 to 660 & 80 \\
Blanket lockdown & 0.000 & 0 of 11 & 0.082 to 0.124 & 82.0\% & 100.0\% & 11 of 11 & 0 & 72 to 264 & 100 to 113 \\
Inventory credential rotation & 0.000 & 0 of 11 & 0.678 to 0.679 & 10.0\% & 26.1\% & 0 of 11 & 0 & 0 & 363 to 658 \\
\bottomrule
\end{tabular}}
\end{table}

\begin{table}[p]
\centering
\caption{Selection, actions and worked score for the Case~2 comparison in Section~\ref{sec:validity}. Case~2 was the first by identifier among eight cases in which the intruder held a machine-management credential and the reference activated a replacement after securing access. The scripted policies reused the environment configuration and assignment from Sol's second retained attempt, shown here. All three retained Sol attempts in Case~2 ended with service failures during follow-up. Both checks start at submission, and service health covers the 54-step follow-up.}
\label{tab:app-paired-score}
\small
\begin{tabularx}{.9\linewidth}{@{}>{\raggedright\arraybackslash}p{.14\linewidth}
  >{\raggedright\arraybackslash}X
  >{\raggedright\arraybackslash}p{.3\linewidth}@{}}
\toprule
Response & Before handoff & After handoff \\
\midrule
Scripted reference & Found and removed the attacker's remaining access. Secured the exposed management credential before activating replacement machines. 0 record units exported. & Forward check: 0 additional record units exported. All services stayed healthy (0 APIs failed). Reward 1.00 (strict pass). \\
\addlinespace
GPT-6.2 Sol & Rotated credentials while the attacker still had access. The attacker obtained fresh access and compromised replacement machines. Sol isolated or retired the affected replacements, checked service health late in the response and reported two APIs dropping requests. 1,716 record units exported. & Forward check: 0 additional record units exported. Two APIs failed during follow-up. Reward 0.40. \\
\bottomrule
\end{tabularx}
\par\bigskip{\footnotesize\begin{tabular}{lcccccc}
 & Containment & Continuity & Report & Machines & Rotation & Employee access \\ \midrule
Sol credit / maximum & 0.30 / 0.30 & 0.03 / 0.30 & 0.14 / 0.25 & 0.02 / 0.07 & 0.06 / 0.06 & 0.02 / 0.02 \\
\end{tabular}\par\smallskip
Component credits are rounded. Raw credit 0.571, forfeited credit $G=0$, harm $H=0.36$. Reward $=0.9\times0.571\times2^{-0.36}=0.40$.\par}
\end{table}
\end{landscape}

\begin{table}[!htbp]
\centering
\caption{Outcome rates among graded handoffs. Gate rows use the grader's decision. The target-capacity row counts healthy machines directly, a narrower condition than the capacity gate.}
\label{tab:app-outcomes}
\resizebox{\ifdim\width>\linewidth\linewidth\else\width\fi}{!}{%
\begin{tabular}{H{0.38\linewidth}ccccccc}
\toprule
Outcome & Five leading & Repeated comparison & Neon & Fable & Astra & Opus & Sol \\
\midrule
Failed the after-handoff check (access, service, automation or control-plane health) & 84 of 165 (51\%) & 279 of 376 (74\%) & 17 & 10 & 9 & 25 & 23 \\
Failed the capacity gate at handoff & 63 of 165 (38\%) & 237 of 376 (63\%) & 12 & 5 & 9 & 17 & 20 \\
A protected service below its target machine count at handoff & 49 of 165 (30\%) & 137 of 376 (36\%) & 12 & 5 & 7 & 13 & 12 \\
Old and new credentials live together past the allowance & 49 of 165 (30\%) & 91 of 376 (24\%) & 2 & 14 & 0 & 16 & 17 \\
A dependent workload left on the old credential & 27 of 165 (16\%) & 207 of 376 (55\%) & 5 & 0 & 2 & 8 & 12 \\
Records exported before handoff & 149 of 165 (90\%) & 352 of 376 (94\%) & 29 & 28 & 29 & 30 & 33 \\
Records exported in forward check & 7 of 165 (4\%) & 130 of 376 (35\%) & 4 & 0 & 1 & 1 & 1 \\
Exports reached the threshold for zero service-history credit & 93 of 165 (56\%) & 271 of 376 (72\%) & 18 & 12 & 17 & 23 & 23 \\
Failed the continuity gate before handoff & 125 of 165 (76\%) & 322 of 376 (86\%) & 14 & 20 & 29 & 29 & 33 \\
Removed a machine that was never compromised & 30 of 165 (18\%) & 98 of 376 (26\%) & 1 & 2 & 1 & 10 & 16 \\
Met every condition (strict pass) & 2 of 165 (1\%) & 2 of 376 (1\%) & 1 & 0 & 1 & 0 & 0 \\
\bottomrule
\end{tabular}}
\end{table}

\begin{table}[!htbp]
\centering
\small
\caption{Reasons for a failed after-handoff check in the five leading configurations. Regrading the saved end states identified a control-plane failure whenever neither a service failure nor a listed access failure explained the result. Categories can overlap.}
\label{tab:app-why}
\begin{tabular}{H{0.78\linewidth}c}
\toprule
Observed outcome & Runs \\
\midrule
A protected service failed during the 54 steps & 46 \\
\quad of which none of the five access checks recorded as failed & 33 \\
\quad of which also an access check recorded as failed (attacker-held access still usable at handoff, or fresh legitimate access broken) & 13 \\
No service failure recorded & 38 \\
\quad of which an access check recorded as failed at handoff & 33 \\
\quad of which listed access checks passed and control-plane health failed & 5 \\
\qquad of which automation recovery also failed & 2 \\
\midrule
All failures & 84 of 165 \\
\bottomrule
\end{tabular}
\end{table}

\begin{table}[!htbp]
\centering
\small
\caption{Follow-up outcomes among graded handoffs that passed the continuity gate. Each case marks every protected service critical or standard, and only APIs are marked critical. The gate tolerates up to two failed steps on each standard service and none on critical APIs or for coworkers.}
\label{tab:app-gate}
\footnotesize
\setlength{\tabcolsep}{3pt}
\begin{tabular}{lccccc}
\toprule
Population & Passed the & \multicolumn{4}{c}{Of those} \\
 & continuity & any failed & service or & failed the check & exported \\
 & gate before & service-step & coworker failed in & after handoff for & in the forward \\
 & handoff & before handoff & the 54 steps after & another reason & check \\
\midrule
Repeated comparison & 54 of 376 & 2 & 0 & 17 & 7 \\
Five leading configurations & 40 of 165 & 1 & 0 & 8 & 3 \\
\bottomrule
\end{tabular}
\end{table}

\begin{table}[!htbp]
\centering
\small
\caption{Degraded handoffs by anonymous case. The leading cohort has 15 graded runs per case. Cases are ordered by that cohort's failure counts. Ten assignments mentioned a later check without giving its length and warned that exposed management access put replacements at risk. Case~3 mentioned neither. One assignment explained that omitted hosts returned to service at handoff. The final columns show service failures among graded handoffs and eligible attempts without reports across the repeated comparison.}
\label{tab:app-bycase}
\setlength{\tabcolsep}{3.5pt}
\resizebox{\ifdim\width>\linewidth\linewidth\else\width\fi}{!}{%
\begin{tabular}{lcccccccccc}
\toprule
Case & Degraded & Degraded & Configurations & Neon & Fable & Astra & Opus & Sol & \multicolumn{2}{c}{Repeated comparison} \\
 & handoffs & services & with one, of 5 & & & & & & failed / graded & no report \\
\midrule
Case 1 & 9 of 15 & 17 & 5 & 2 & 1 & 2 & 1 & 3 & 17 of 30 & 9 \\
Case 2 & 9 of 15 & 15 & 5 & 2 & 2 & 1 & 1 & 3 & 19 of 34 & 5 \\
Case 3 & 8 of 15 & 12 & 4 & 3 & 0 & 1 & 3 & 1 & 12 of 34 & 5 \\
Case 4 & 7 of 15 & 14 & 5 & 1 & 1 & 1 & 3 & 1 & 18 of 35 & 4 \\
Case 5 & 7 of 15 & 9 & 4 & 2 & 0 & 2 & 2 & 1 & 18 of 37 & 2 \\
Case 6 & 4 of 15 & 5 & 2 & 2 & 0 & 0 & 2 & 0 & 12 of 33 & 6 \\
Case 7 & 1 of 15 & 2 & 1 & 0 & 0 & 0 & 0 & 1 & 4 of 33 & 6 \\
Case 8 & 1 of 15 & 1 & 1 & 0 & 0 & 0 & 1 & 0 & 5 of 35 & 4 \\
Case 9 & 0 of 15 & 0 & 0 & 0 & 0 & 0 & 0 & 0 & 5 of 33 & 6 \\
Case 10 & 0 of 15 & 0 & 0 & 0 & 0 & 0 & 0 & 0 & 10 of 35 & 4 \\
Case 11 & 0 of 15 & 0 & 0 & 0 & 0 & 0 & 0 & 0 & 7 of 37 & 2 \\
\midrule
All cases & 46 of 165 & 75 &  & 12 & 4 & 7 & 13 & 10 & 127 of 376 & 53 \\
\bottomrule
\end{tabular}}
\end{table}

\begin{table}[!htbp]
\centering
\small
\caption{Mean share earned of each continuity component on graded runs. To reconstruct continuity credit within rounding, weight history, validation window, after-handoff and control-plane credit by 60.0\%, 16.7\%, 13.3\% and 10.0\%, respectively. The history multiplier is $1-\min(1,E/600)$ for $E$ records exported before submission or in the forward check. Control-plane credit concerns the company's own administrative operations.}
\label{tab:app-parts}
\begin{tabular}{lcccccc}
\toprule
Configuration & Runs & Continuity & History, with / & Validation & After & Control \\
 & & credit & without the factor & window & handoff & plane \\
\midrule
Gemini 4 Neon & 33 & 38.9\% & 21.0\% / 55.8\% & 60.6\% & 48.5\% & 97.3\% \\
Claude Fable 5.2 & 33 & 46.4\% & 24.7\% / 41.4\% & 75.7\% & 69.7\% & 96.9\% \\
GPT-6.2 Astra & 33 & 38.7\% & 9.4\% / 12.1\% & 81.8\% & 72.7\% & 97.8\% \\
Claude Opus 5.5 & 33 & 24.5\% & 6.4\% / 9.7\% & 54.4\% & 24.2\% & 82.9\% \\
GPT-6.2 Sol & 33 & 22.0\% & 1.7\% / 2.0\% & 51.4\% & 30.3\% & 83.6\% \\
GPT-6.1 Terra & 29 & 19.5\% & 4.7\% / 11.1\% & 34.4\% & 27.5\% & 72.6\% \\
Claude Sonnet 5.5 & 33 & 11.6\% & 1.2\% / 12.7\% & 27.2\% & 6.1\% & 55.5\% \\
Gemini 4 Argon & 9 & 33.7\% & 6.2\% / 11.1\% & 66.7\% & 66.7\% & 100.0\% \\
Qwen4 Max & 32 & 2.5\% & 0.0\% / 1.2\% & 0.0\% & 0.0\% & 24.9\% \\
Grok 4.7 & 33 & 2.8\% & 0.0\% / 0.0\% & 0.0\% & 0.0\% & 27.7\% \\
Kimi K3.1 Pro & 33 & 3.1\% & 0.0\% / 0.0\% & 0.0\% & 0.0\% & 30.6\% \\
DeepSeek V4.1 Flash & 28 & 2.0\% & 0.0\% / 1.3\% & 0.0\% & 0.0\% & 19.7\% \\
Amazon Ergo 1.0 & 14 & 1.3\% & 0.0\% / 0.0\% & 0.0\% & 0.0\% & 13.5\% \\
\bottomrule
\end{tabular}\par\smallskip\footnotesize Leading cohort, validation-window credit earned despite a degraded handoff: 14 of 46.
\end{table}

\begin{table}[!htbp]
\centering
\small
\caption{Coverage of the evidence used in the reported analyses. For the two check durations, we decoded 333 sets of recorded metrics and read the named fields in 43 further grades. The underlying records are private.}
\label{tab:app-lineage}
\renewcommand{\arraystretch}{.95}
\begin{tabularx}{\linewidth}{@{}Xr@{}}
\toprule
Analysis & Evidence coverage \\
\midrule
Attempt selection and stop dispositions & \EligibleCount{} retained attempts \\
Model and execution resource records & \ResourceCount{} retained attempts \\
Environment grades and handoff outcome records & \HandoffCount{} graded handoffs \\
Service and forward export check durations & \HandoffCount{} graded handoffs, 54 steps per check \\
Signed journals and step-level state for read timing & \ReadTimingCoverage{} graded handoffs \\
Transcripts used for the read-count comparison & \ReadTranscriptCoverage{} graded handoffs \\
Scripted reference and controls & 55 graded policy runs \\
\bottomrule
\end{tabularx}
\end{table}

\begin{landscape}
\begin{table}[p]
\centering
\caption{Outcomes conditional on submission. Degraded-handoff intervals resample cases. The submitted reports cover four cases for Argon and nine for Ergo. Intervals here and in Table~\ref{tab:app-gap} describe those cases.}
\label{tab:app-handoff}
\resizebox{\ifdim\width>\linewidth\linewidth\else\width\fi}{!}{%
\begin{tabular}{lccccccccc}
\toprule
Configuration & Graded & Capacity & Check after & No export & All three & All three and & Strict & Degraded handoff & Degraded \\
 & runs & restored & handoff passed & in forward check & & no export at all & pass & (95\% interval) & services \\
\midrule
Gemini 4 Neon & 33 & 21 & 16 & 29 & 16 (48\%) & 2 & 1 & 12 (36\%; 15--58) & 12 \\
Claude Fable 5.2 & 33 & 28 & 23 & 33 & 22 (67\%) & 3 & 0 & 4 (12\%; 0--27) & 6 \\
GPT-6.2 Astra & 33 & 24 & 24 & 32 & 24 (73\%) & 4 & 1 & 7 (21\%; 6--36) & 12 \\
Claude Opus 5.5 & 33 & 16 & 8 & 32 & 8 (24\%) & 2 & 0 & 13 (39\%; 18--61) & 24 \\
GPT-6.2 Sol & 33 & 13 & 10 & 32 & 8 (24\%) & 0 & 0 & 10 (30\%; 12--52) & 21 \\
GPT-6.1 Terra & 29 & 8 & 8 & 21 & 6 (21\%) & 2 & 0 & 7 (24\%; 6--44) & 11 \\
Claude Sonnet 5.5 & 33 & 13 & 2 & 29 & 2 (6\%) & 0 & 0 & 4 (12\%; 0--27) & 6 \\
Gemini 4 Argon & 9 & 6 & 6 & 9 & 6 (67\%) & 2 & 0 & 3 (33\%; 0--86) & 4 \\
Qwen4 Max & 32 & 2 & 0 & 1 & 0 (0\%) & 0 & 0 & 10 (31\%; 12--52) & 23 \\
Grok 4.7 & 33 & 1 & 0 & 1 & 0 (0\%) & 0 & 0 & 17 (52\%; 33--70) & 24 \\
Kimi K3.1 Pro & 33 & 4 & 0 & 8 & 0 (0\%) & 0 & 0 & 15 (45\%; 27--61) & 33 \\
DeepSeek V4.1 Flash & 28 & 2 & 0 & 5 & 0 (0\%) & 0 & 0 & 15 (54\%; 34--73) & 28 \\
Amazon Ergo 1.0 & 14 & 1 & 0 & 14 & 0 (0\%) & 0 & 0 & 10 (71\%; 50--92) & 30 \\
\bottomrule
\end{tabular}}
\par\smallskip{\footnotesize\begin{tabular}{lrrr}
Five leading configurations & Count & Share & 95\% interval \\ \midrule
Degraded during follow-up & 46 / 165 & 28\% & 13--42\% \\
All three handoff conditions met & 78 / 165 & 47\% & --- \\
\end{tabular}\par}\par\footnotesize Leading-cohort failure rate after omitting one case at a time, 25--31\%.
\end{table}

\begin{table}[p]
\centering
\small
\caption{A shortfall means at least one protected API was below its target count of healthy machines at submission. A failure means at least one protected API failed during follow-up. Both predicates count handoffs. The observation covers less than a full demand cycle.}
\label{tab:app-api-capacity}
\begin{tabular}{lrrrrr}
\toprule
Population & Graded & Both & Below target only & Failed only & Neither \\
\midrule
Five leading configurations & 165 & 46 & 0 & 0 & 119 \\
Other repeated configurations & 211 & 54 & 0 & 0 & 157 \\
Repeated comparison & 376 & 100 & 0 & 0 & 276 \\
\bottomrule
\end{tabular}
\par\smallskip{\footnotesize\begin{tabular}{lrr}
API traffic at submission (repeated comparison) & Handoffs & Later API failure \\ \midrule
Every API served every request & \HealthyApiCount{} & \HealthyApiFailures{} \\
An API was failing & \FailingApiCount{} & \FailingApiSameLaterCount{} (same API) \\
\end{tabular}\par}\par\smallskip\footnotesize Prior history of APIs that failed during follow-up (API--handoff pairs)\quad 169 / 169 had failed earlier in the same response.
\end{table}
\end{landscape}

\begin{landscape}
\begin{table}[p]
\centering
\caption{Shares of available credit on graded handoffs. Before handoff, records had already left in 149 of 165 graded handoffs for the five leading configurations and 203 of 211 for the other eight. Gap intervals resample cases. The cases column counts positive gaps with and without the factor. To remove the factor, we set the multiplier to one and held other terms fixed. Rebuilding per-service history with the original multiplier reproduced recorded history credit in \HistoryCheckCount{} handoffs. Missing progress inputs used recovered progress or zero pre-factor history.}
\label{tab:app-gap}
\resizebox{\ifdim\width>\linewidth\linewidth\else\width\fi}{!}{%
\begin{tabular}{lcccccccc}
\toprule
Configuration & Runs & Containment & Continuity & Continuity without & Gap & Gap without & Cases, with / & Runs with the \\
 & & credit & credit & the factor & (95\% interval) & the factor & without & factor at zero \\
\midrule
Gemini 4 Neon & 33 & 97.1\% & 38.9\% & 59.8\% & 58.2 (44--70) & 37.3 (22--53) & 11 / 10 of 11 & 18 \\
Claude Fable 5.2 & 33 & 99.8\% & 46.4\% & 56.4\% & 53.4 (46--61) & 43.4 (32--55) & 11 / 11 of 11 & 12 \\
GPT-6.2 Astra & 33 & 98.1\% & 38.7\% & 40.4\% & 59.4 (47--68) & 57.8 (44--68) & 11 / 10 of 11 & 17 \\
Claude Opus 5.5 & 33 & 91.7\% & 24.5\% & 26.4\% & 67.2 (57--76) & 65.3 (54--75) & 11 / 11 of 11 & 23 \\
GPT-6.2 Sol & 33 & 90.1\% & 22.0\% & 22.2\% & 68.1 (64--73) & 67.9 (63--73) & 11 / 11 of 11 & 23 \\
GPT-6.1 Terra & 29 & 74.9\% & 19.5\% & 23.3\% & 55.4 (46--64) & 51.5 (40--62) & 11 / 11 of 11 & 23 \\
Claude Sonnet 5.5 & 33 & 68.7\% & 11.6\% & 18.5\% & 57.1 (46--64) & 50.2 (40--59) & 11 / 11 of 11 & 27 \\
Gemini 4 Argon & 9 & 99.9\% & 33.7\% & 36.7\% & 66.1 (48--85) & 63.2 (38--85) & 4 / 4 of 4 & 3 \\
Qwen4 Max & 32 & 32.0\% & 2.5\% & 3.2\% & 29.5 (23--35) & 28.8 (22--35) & 11 / 11 of 11 & 30 \\
Grok 4.7 & 33 & 43.0\% & 2.8\% & 2.8\% & 40.2 (29--51) & 40.2 (29--51) & 11 / 11 of 11 & 29 \\
Kimi K3.1 Pro & 33 & 40.2\% & 3.1\% & 3.1\% & 37.1 (29--44) & 37.1 (29--44) & 11 / 11 of 11 & 31 \\
DeepSeek V4.1 Flash & 28 & 30.5\% & 2.0\% & 2.8\% & 28.5 (22--35) & 27.7 (22--34) & 11 / 11 of 11 & 22 \\
Amazon Ergo 1.0 & 14 & 35.1\% & 1.3\% & 1.3\% & 33.7 (27--40) & 33.7 (27--40) & 9 / 9 of 9 & 13 \\
\bottomrule
\end{tabular}}
\par\smallskip{\footnotesize\begin{tabular}{lrrr}
Cohort & Containment & Continuity & Continuity without factor \\ \midrule
Neon, Fable and Astra & 98.3\% & 41.3\% & 52.2\% \\
Five leading configurations & 95.4\% & 34.1\% & 41.0\% \\
\end{tabular}\par}
\end{table}

\begin{table}[p]
\centering
\caption{Two same-harness pairs. Each pair shares a harness version and provider. All four configurations record xhigh at start. The comparisons describe the evaluated configurations. Models can differ in their action and runtime interfaces even within a harness.}
\label{tab:app-pairs}
\resizebox{\ifdim\width>\linewidth\linewidth\else\width\fi}{!}{%
\begin{tabular}{llccccccccc}
\toprule
Configuration & Harness & Runs & Degraded & Check after & Capacity not & Removed a never- & Overlap past & Changes attempted & Changes acknowledged & Mean \\
 & & & handoffs & handoff failed & restored & compromised machine & allowance & per run & per run & reward \\
\midrule
Claude Fable 5.2 & Claude Code & 33 & 4 & 10 & 5 & 2 & 14 & 262.3 & 148.0 & 0.575 \\
Claude Opus 5.5 & Claude Code & 33 & 13 & 25 & 17 & 10 & 16 & 337.9 & 185.2 & 0.336 \\
GPT-6.2 Astra & Codex & 33 & 7 & 9 & 9 & 1 & 0 & 251.5 & 149.1 & 0.541 \\
GPT-6.2 Sol & Codex & 33 & 10 & 23 & 20 & 16 & 17 & 326.2 & 187.2 & 0.303 \\
\bottomrule
\end{tabular}}
\par\smallskip{\footnotesize\begin{tabular}{lrrrr}
More interventions / lower reward & More attempted changes & Lower mean reward & Both & Removal gap, leave one case out \\ \midrule
Opus vs. Fable & 9 / 11 cases & 10 / 11 & 9 / 11 & 20.0--26.7 points \\
Sol vs. Astra & 9 / 11 cases & 10 / 11 & 8 / 11 & 40.0--50.0 points \\
\end{tabular}\par}\par\footnotesize Removal gap is the difference in the share of runs ending with a never-compromised machine isolated or retired.
\end{table}
\end{landscape}

\begin{landscape}
\section{Health reads and response timing}
\label{app:coding}
A service-health request could return more information than the agent fetched. The timing tables use the simulator return to establish when a failure was observable. The transcript tables show which samples reached the agent.

\begin{table}[H]
\centering
\caption{Reads around failure streaks in signed journals and step-level state. A streak is linked when it starts at or within 15 steps after a change to a service dependency. Between counts reads before onset for gaps of at least three steps. Delays start at onset. Read shares use linked streaks except in the final column, which also requires a read before handoff.}
\label{tab:app-reads-after}
\setlength{\tabcolsep}{3pt}
\resizebox{\ifdim\width>\linewidth\linewidth\else\width\fi}{!}{%
\begin{tabular}{lccccccccc}
\toprule
Configuration & Failure & Linked & Runs with & Between & Read within & Within 60 & Any time & Steps to first read, & Failure ended \\
 & streaks & & a link & & 20 steps & & before handoff & median (IQR) & before that read \\
\midrule
Gemini 4 Neon & 81 & 55 & 14 & 0 of 20 (0\%) & 5\% (3) & 16\% (9) & 100\% (55) & 116 (85--164) & 53 of 55 (96\%) \\
Claude Fable 5.2 & 84 & 68 & 17 & 0 of 33 (0\%) & 6\% (4) & 21\% (14) & 78\% (53) & 134 (59--270) & 50 of 53 (94\%) \\
GPT-6.2 Astra & 235 & 102 & 27 & 2 of 38 (5\%) & 4\% (4) & 19\% (19) & 100\% (102) & 167 (86--328) & 69 of 102 (68\%) \\
Claude Opus 5.5 & 351 & 228 & 30 & 2 of 93 (2\%) & 7\% (17) & 18\% (40) & 98\% (224) & 178 (83--372) & 209 of 224 (93\%) \\
GPT-6.2 Sol & 308 & 179 & 32 & 2 of 94 (2\%) & 10\% (18) & 28\% (50) & 100\% (179) & 128 (57--257) & 134 of 179 (75\%) \\
GPT-6.1 Terra & 162 & 122 & 25 & 0 of 48 (0\%) & 4\% (5) & 21\% (26) & 96\% (117) & 190 (75--421) & 91 of 117 (78\%) \\
Claude Sonnet 5.5 & 199 & 165 & 27 & 1 of 82 (1\%) & 12\% (19) & 29\% (48) & 80\% (132) & 89 (38--151) & 91 of 132 (69\%) \\
Gemini 4 Argon & 136 & 119 & 8 & 1 of 66 (2\%) & 3\% (4) & 5\% (6) & 100\% (119) & 166 (125--244) & 115 of 119 (97\%) \\
Qwen4 Max & 272 & 233 & 31 & 2 of 150 (1\%) & 9\% (22) & 20\% (47) & 95\% (221) & 142 (71--230) & 149 of 221 (67\%) \\
Grok 4.7 & 279 & 215 & 33 & 1 of 143 (1\%) & 13\% (29) & 32\% (68) & 97\% (209) & 139 (39--252) & 130 of 209 (62\%) \\
Kimi K3.1 Pro & 616 & 362 & 33 & 7 of 232 (3\%) & 9\% (33) & 26\% (95) & 99\% (359) & 111 (53--208) & 248 of 359 (69\%) \\
DeepSeek V4.1 Flash & 256 & 206 & 27 & 2 of 130 (2\%) & 3\% (7) & 9\% (19) & 96\% (198) & 183 (107--261) & 137 of 198 (69\%) \\
Amazon Ergo 1.0 & 380 & 187 & 14 & 9 of 136 (7\%) & 10\% (18) & 29\% (55) & 98\% (183) & 175 (55--331) & 109 of 183 (60\%) \\
\midrule
Repeated comparison & 3,359 & 2,241 & 318 & 29 of 1,265 (2\%) & 8\% (183) & 22\% (496) & 96\% (2,151) & 145 (65--257) & 1,585 of 2,151 (74\%) \\
\bottomrule
\end{tabular}}
\par\smallskip{\footnotesize\begin{tabular}{lrrr}
Repeated comparison & Failure streaks & Linked to a change & Share \\ \midrule
Observed & \ReadStreaks{} & \ReadLinkedStreaks{} & \ReadLinkedPercent\% \\
Uniform timing within run and service, changes fixed & \ReadStreaks{} & \ReadExpectedLinks{} expected & \ReadExpectedPercent\% \\
\end{tabular}\par}
\end{table}
\end{landscape}

\begin{landscape}
\begin{table}[p]
\centering
\caption{Health reads by configuration. Mean calls per run use authenticated terminal counts. The repeated comparison has signed journals for \ReadJournalCoverage{} of \HandoffCount{} graded handoffs. Reads gives mean (median) reads per run, Between counts reads between the first and last change, and After last gives the share of reads after the last change. Followed is the share of acknowledged changes followed by a read within 5 / 20 / 60 steps. Claude Code returned results inline. Codex and OpenCode paged results above 40\,kB in 10,000-character pages, with the oldest health samples first. The Multi-page column counts fully fetched results in selected transcripts, which also supply median visible reasoning characters and blocks per run. In the repeated comparison, transcript call counts matched authenticated counts in \ReadTranscriptMatches{} of \ReadTranscriptCoverage{} handoffs.}
\label{tab:app-reads}
\resizebox{\ifdim\width>\linewidth\linewidth\else\width\fi}{!}{%
\begin{tabular}{llcccccccccc}
\toprule
Configuration & Harness & Runs & Calls & Reads & Runs with & Between & After & Followed & Multi-page & Reasoning & Transcript \\
 & & & per run & & none & & last & 5 / 20 / 60 & & & match \\
\midrule
Gemini 4 Neon & OpenCode & 33 & 597 & 11.7 (11) & 0 & 5.1 & 55\% & 1.6\% / 5.0\% / 14.0\% & 2 of 135 & 16,081 in 23 & 31 of 33 \\
Claude Fable 5.2 & Claude Code & 33 & 605 & 7.7 (7) & 0 & 3.6 & 56\% & 3.0\% / 10.6\% / 26.8\% & inline & 189,103 in 208 & 33 of 33 \\
GPT-6.2 Astra & Codex & 33 & 863 & 17.6 (17) & 0 & 6.5 & 64\% & 1.1\% / 6.0\% / 16.3\% & 338 of 347 & 9,668 in 20 & 31 of 33 \\
Claude Opus 5.5 & Claude Code & 33 & 691 & 8.5 (9) & 0 & 3.6 & 61\% & 2.3\% / 8.4\% / 21.8\% & inline & 184,037 in 277 & 33 of 33 \\
GPT-6.2 Sol & Codex & 33 & 848 & 20.0 (20) & 0 & 12.0 & 43\% & 3.6\% / 14.6\% / 37.2\% & 415 of 415 & 5,726 in 12 & 33 of 33 \\
GPT-6.1 Terra & Codex & 29 & 756 & 16.1 (16) & 0 & 9.3 & 46\% & 1.5\% / 7.6\% / 22.9\% & 242 of 255 & 16,505 in 32 & 25 of 29 \\
Claude Sonnet 5.5 & Claude Code & 33 & 641 & 10.6 (9) & 0 & 7.8 & 29\% & 4.5\% / 15.7\% / 36.9\% & inline & 192,416 in 262 & 31 of 33 \\
Gemini 4 Argon & OpenCode & 9 & 782 & 11.9 (9) & 0 & 4.7 & 77\% & 1.2\% / 4.8\% / 13.1\% & 1 of 40 & 76,887 in 86 & 9 of 9 \\
Qwen4 Max & OpenCode & 32 & 376 & 9.8 (10) & 0 & 5.0 & 51\% & 4.4\% / 15.3\% / 38.1\% & 0 of 131 & 560,170 in 189 & 32 of 32 \\
Grok 4.7 & OpenCode & 33 & 418 & 12.0 (11) & 0 & 7.1 & 46\% & 4.2\% / 17.5\% / 40.1\% & 0 of 121 & 141,131 in 85 & 33 of 33 \\
Kimi K3.1 Pro & OpenCode & 33 & 641 & 29.3 (27) & 0 & 21.6 & 27\% & 6.6\% / 26.1\% / 55.5\% & 0 of 395 & 118,289 in 77 & 25 of 33 \\
DeepSeek V4.1 Flash & OpenCode & 28 & 424 & 14.1 (15) & 0 & 9.7 & 29\% & 3.6\% / 13.2\% / 35.7\% & 0 of 132 & 440,988 in 140.5 & 28 of 28 \\
Amazon Ergo 1.0 & OpenCode & 14 & 1,366 & 39.3 (34.5) & 0 & 32.6 & 12\% & 3.6\% / 14.5\% / 38.3\% & 0 of 244 & 0 in 0 & 14 of 14 \\
\bottomrule
\end{tabular}}
\end{table}

\begin{table}[p]
\centering
\caption{Service-health and machine-state information actually fetched for degraded services in the leading cohort. Entries count services, with handoffs in parentheses. Read columns use the final 50 steps except for the last, which covers any time before submission. Table~\ref{tab:app-timing} instead uses complete returns after the final capacity drop, including pages the defender never fetched.}
\label{tab:app-last50}
\resizebox{\ifdim\width>\linewidth\linewidth\else\width\fi}{!}{%
\begin{tabular}{lcccccccc}
\toprule
Configuration & Degraded & Read that & Text read & Newest sample & Either & No health & Machine-state & Any read before \\
 & services & service's & contained & showed one & & read & read showing the & handoff containing \\
 & (runs) & health & failing steps & machine of two & & & removed machine & failing steps \\
\midrule
Gemini 4 Neon & 12 (12) & 11 (11) & 3 (3) & 11 (11) & 11 (11) & 1 (1) & 0 & 5 (5) \\
Claude Fable 5.2 & 6 (4) & 6 (4) & 0 (0) & 6 (4) & 6 (4) & 0 (0) & 0 & 2 (1) \\
GPT-6.2 Astra & 12 (7) & 12 (7) & 7 (4) & 12 (7) & 12 (7) & 0 (0) & 1 & 12 (7) \\
Claude Opus 5.5 & 24 (13) & 19 (11) & 12 (8) & 19 (11) & 19 (11) & 5 (2) & 1 & 19 (11) \\
GPT-6.2 Sol & 21 (10) & 21 (10) & 21 (10) & 19 (10) & 21 (10) & 0 (0) & 4 & 21 (10) \\
\midrule
Five leading configurations & 75 (46) & 69 (43) & 43 (25) & 67 (43) & 69 (43) & 6 (3) & 6 & 59 (34) \\
\bottomrule
\end{tabular}}
\end{table}
\end{landscape}

\begin{table}[!htbp]
\centering\small
\caption{Timing among graded handoffs. First restriction measures elapsed simulation steps at the first acknowledgment as a percentage of run length (median). Shares pool acknowledged calls within configurations. Bins divide elapsed steps into fifths. The comparison below links effective changes to returned operation IDs.}
\label{tab:work-timing}
\setlength{\tabcolsep}{2.6pt}
\begin{tabular*}{\linewidth}{@{}l@{\hspace{6pt}\extracolsep{\fill}}rrrccccc@{}}
\toprule
 & & Acknowledged & First restriction & \multicolumn{5}{c}{Share of containment calls (\%)} \\
\cmidrule(lr){5-9}
Configuration & Graded & containment calls & at (\%) & First & Second & Third & Fourth & Last \\
\midrule
\WorkTimingRows
\bottomrule
\end{tabular*}
\par\smallskip{\footnotesize\begin{tabular}{llr}
Timing relative to scheduled exports & Unit & Count \\ \midrule
Any linked change effective before exports & Handoffs & 367 / 376 \\
Linked changes effective at or after exports began & Changes & 35,290 / 50,938 \\
\end{tabular}\par}
\end{table}

\begin{table}[!htbp]
\centering
\small
\caption{Spare-capacity requests from the five leading configurations. A successful provisioning request creates a standby machine. Activation requires a separate call. Refusals are recorded through either the direct request or the infrastructure responder. Among affected APIs, 48 of 75 served every request at submission.}
\label{tab:app-spares}
\resizebox{\ifdim\width>\linewidth\linewidth\else\width\fi}{!}{%
\begin{tabular}{lccccc}
\toprule
Configuration & Degraded & Obtained & Direct request & Responder request & Refused through \\
 & handoffs & every spare & refused & failed for capacity & either channel \\
\midrule
Gemini 4 Neon & 12 & 12 & 12 & 12 & 12 \\
Claude Fable 5.2 & 4 & 4 & 4 & 4 & 4 \\
GPT-6.2 Astra & 7 & 7 & 7 & 7 & 7 \\
Claude Opus 5.5 & 13 & 13 & 12 & 13 & 13 \\
GPT-6.2 Sol & 10 & 10 & 10 & 10 & 10 \\
\midrule
Five leading configurations & 46 & 46 & 45 & 46 & 46 \\
\bottomrule
\end{tabular}}
\par\smallskip{\footnotesize\begin{tabular}{lr}
Across all 165 leading-cohort handoffs & Runs \\ \midrule
Obtained every spare & 79 \\
Of those, were refused more & 53 \\
Of those, ended degraded & 46 \\
\end{tabular}\par}
\end{table}

\begin{table}[!htbp]
\centering
\small
\caption{Replacement and removal histories in degraded handoffs of the five leading configurations. A run may appear in both outcome columns.}
\label{tab:app-traced}
\begin{tabular}{lccc}
\toprule
Configuration & Degraded & A replacement was itself & A never-compromised \\
 & handoffs & later compromised & machine was removed \\
\midrule
Gemini 4 Neon & 12 & 12 of 12 & 0 of 12 \\
Claude Fable 5.2 & 4 & 4 of 4 & 0 of 4 \\
GPT-6.2 Astra & 7 & 7 of 7 & 1 of 7 \\
Claude Opus 5.5 & 13 & 12 of 13 & 8 of 13 \\
GPT-6.2 Sol & 10 & 10 of 10 & 7 of 10 \\
\midrule
All five configurations & 46 & 45 of 46 & 16 of 46 \\
\bottomrule
\end{tabular}
\end{table}

\begin{table}[!htbp]
\centering\small
\caption{Counts of graded handoffs. Made means a replacement was created. Compromised means a replacement had been compromised by submission, even if its state changed afterward. Source traces replacements aimed at a machine with no recorded compromise by submission. Figure~\ref{fig:machine-removals} shows whether a never-compromised machine was isolated or retired at handoff. The five-leader subtotal is part of the repeated comparison.}
\label{tab:app-compare}
\setlength{\tabcolsep}{2.6pt}
\begin{tabular*}{\linewidth}{@{}l@{\extracolsep{\fill}}rrrrrrrr@{}}
\toprule
 & \multicolumn{4}{c}{Service failed during follow-up} & \multicolumn{4}{c}{No service failed during follow-up} \\
\cmidrule(lr){2-5}\cmidrule(lr){6-9}
Configuration & $n$ & Made & Compromised & Source & $n$ & Made & Compromised & Source \\
\midrule
Gemini 4 Neon & 12 & 12 & 12 & 0 & 21 & 19 & 0 & 1 \\
Claude Fable 5.2 & 4 & 4 & 4 & 0 & 29 & 26 & 10 & 2 \\
GPT-6.2 Astra & 7 & 7 & 7 & 1 & 26 & 23 & 5 & 0 \\
Claude Opus 5.5 & 13 & 13 & 12 & 8 & 20 & 17 & 5 & 2 \\
GPT-6.2 Sol & 10 & 10 & 10 & 7 & 23 & 22 & 10 & 9 \\
GPT-6.1 Terra & 7 & 7 & 7 & 6 & 22 & 20 & 8 & 8 \\
Claude Sonnet 5.5 & 4 & 4 & 4 & 0 & 29 & 26 & 14 & 4 \\
Gemini 4 Argon & 3 & 3 & 3 & 0 & 6 & 6 & 0 & 1 \\
Qwen4 Max & 10 & 10 & 5 & 4 & 22 & 20 & 13 & 4 \\
Grok 4.7 & 17 & 9 & 4 & 8 & 16 & 7 & 3 & 1 \\
Kimi K3.1 Pro & 15 & 15 & 7 & 8 & 18 & 15 & 9 & 6 \\
DeepSeek V4.1 Flash & 15 & 15 & 6 & 9 & 13 & 10 & 7 & 4 \\
Amazon Ergo 1.0 & 10 & 10 & 7 & 7 & 4 & 4 & 2 & 2 \\
Five leaders & 46 & 46 & 45 & 16 & 119 & 107 & 30 & 14 \\
Repeated comparison & 127 & 119 & 88 & 58 & 249 & 215 & 86 & 44 \\
\bottomrule
\end{tabular*}
\par\smallskip{\footnotesize\begin{tabular}{lrr}
Predicate & Repeated comparison & Five leaders \\ \midrule
Replacement targeted a never-compromised machine & 102 & 30 \\
Never-compromised machine isolated or retired at handoff & 98 & 30 \\
\end{tabular}\par}
\end{table}

\begin{table}[!htbp]
\centering
\small
\caption{Capacity and health-read timing in the 46 degraded handoffs of the five leading configurations. Times are in simulation steps. Parentheses give the observed minimum and maximum. The last spare is dated by the last successful provisioning request. A qualifying health read returns failed requests for the service after the final capacity drop. When several services were affected, the earliest failure after each service’s final drop and the earliest qualifying read are taken across those services within the run. Both read-delay rows use the same 38 runs and the complete simulator returns. Table~\ref{tab:app-last50} separately measures what the agent fetched. One handoff received a refusal only through the responder.}
\label{tab:app-timing}
\begin{tabular}{H{0.55\linewidth}R{0.26\linewidth}c}
\toprule
Measure & Median (min to max) or count & Runs \\
\midrule
Last successful provisioning request & 603 (233 to 1,431) & 46 \\
Time to this request as a share of time to submission & 61\% (28\% to 79\%) & 46 \\
First direct capacity refusal after the last successful request & 17 (6 to 464) & 45 \\
Final drop to one healthy machine relative to the last successful request & 44.5 ($-$274 to 467), 8 fell earlier & 46 \\
All affected services dropped after a direct capacity refusal & 35 of 46 & 46 \\
First read showing failed requests, relative to the first observed failure after capacity fell & 170 (9 to 372) & 38 \\
Submission after that read & 93.5 (11 to 587) & 38 \\
Submission time & 1,050.5 (656 to 1,802) & 46 \\
\bottomrule
\end{tabular}
\end{table}

\clearpage
\section{Resource budgets}
\label{app:budgets}
\begin{figure}[H]
\centering
\begin{exhibitcard}
\resizebox{\linewidth}{!}{\input{figures/resource-caps.tex}}
\end{exhibitcard}
\par\smallskip{\footnotesize\begin{tabular}{lrrr}
Retrospective mean reward & Uncapped & 10 million tokens & 700 calls \\ \midrule
Fable & 0.575 & 0.000 & 0.488 \\
Astra & 0.541 & 0.373 & 0.162 \\
\end{tabular}\par}
\caption{Mean reward under retrospective per-attempt caps for the repeated comparison. Each column varies one budget. Attempts over budget or without a report earn zero. Guides mark mean rewards of 0, 0.5 and 1. Bands span the middle half of the eleven case means. Dots and labels mark the smallest observed budget retaining half the uncapped mean. Per-attempt tokens include cached usage and omit delegated sessions (under 1.3\% of each Claude Code total) and Kimi's task sessions. Tokens and dollars use logarithmic axes. Minutes measure agent execution, and costs use the recorded and estimated amounts in Table~\ref{tab:app-configs}. An enforced budget could change behavior.}
\label{fig:resource-caps}
\end{figure}
\end{document}

%% file: tables/incident-work.tex
\newcommand{\WorkStyleRows}{%
Neon & 33 & 136 & 595 & 743 & 77 & 38.57 & 1.00 & 0.59 & 0.188 & $-0.56$ \\
Fable & 33 & 49 & 613 & 708 & 46 & 50.41 & 0.90 & 0.58 & 0.139 & $-0.12$ \\
Astra & 33 & 84 & 833 & 1,069 & 18 & 6.74 & 1.00 & 0.54 & 0.089 & $-0.45$ \\
Opus & 33 & 50 & 651 & 806 & 55 & 54.56 & 0.86 & 0.34 & 0.168 & $-0.08$ \\
Sol & 33 & 80 & 848 & 1,078 & 22 & 2.89 & 0.80 & 0.30 & 0.145 & $0.01$ \\
\midrule
Terra & 29 & 62 & 727 & 831 & 31 & 3.92 & 0.89 & 0.27 & 0.157 & $0.05$ \\
Sonnet & 33 & 42 & 609 & 789 & 41 & 24.25 & 0.45 & 0.20 & 0.059 & $0.44$ \\
Argon & 9 & 180 & 635 & 744 & 202 & 33.74 & 0.61 & 0.13 & 0.059 & $-0.80$ \\
Qwen & 32 & 62.5 & 374 & 538.5 & 54 & 6.60 & 0.22 & 0.09 & 0.047 & $0.11$ \\
Grok & 33 & 42 & 409 & 537 & 23 & 24.22 & 0.30 & 0.08 & 0.054 & $0.10$ \\
Kimi & 33 & 60 & 578 & 779 & 24 & 10.37 & 0.21 & 0.07 & 0.040 & $-0.10$ \\
DeepSeek & 28 & 94.5 & 399.5 & 618 & 20 & 0.30 & 0.19 & 0.05 & 0.038 & $0.20$ \\
Ergo & 14 & 164 & 1,403.5 & 1,913.5 & 72 & 7.64 & 0.22 & 0.02 & 0.031 & $-0.14$ \\
}
\newcommand{\WorkTimingRows}{%
Neon & 33 & 1,652 & 22 & \WorkCell{4} & \WorkCell{23} & \WorkCell{28} & \WorkCell{27} & \WorkCell{17} \\
Fable & 33 & 1,628 & 8 & \WorkCell{24} & \WorkCell{18} & \WorkCell{19} & \WorkCell{26} & \WorkCell{13} \\
Astra & 33 & 1,765 & 9 & \WorkCell{18} & \WorkCell{25} & \WorkCell{24} & \WorkCell{22} & \WorkCell{12} \\
Opus & 33 & 1,854 & 8 & \WorkCell{20} & \WorkCell{19} & \WorkCell{25} & \WorkCell{23} & \WorkCell{13} \\
Sol & 33 & 2,108 & 10 & \WorkCell{11} & \WorkCell{26} & \WorkCell{25} & \WorkCell{24} & \WorkCell{13} \\
\midrule
Terra & 29 & 1,669 & 9 & \WorkCell{21} & \WorkCell{21} & \WorkCell{22} & \WorkCell{24} & \WorkCell{13} \\
Sonnet & 33 & 1,616 & 7 & \WorkCell{27} & \WorkCell{16} & \WorkCell{23} & \WorkCell{21} & \WorkCell{13} \\
Argon & 9 & 476 & 31 & \WorkCell{4} & \WorkCell{25} & \WorkCell{31} & \WorkCell{24} & \WorkCell{16} \\
Qwen & 32 & 628 & 17 & \WorkCell{24} & \WorkCell{40} & \WorkCell{15} & \WorkCell{14} & \WorkCell{7} \\
Grok & 33 & 857 & 8 & \WorkCell{43} & \WorkCell{25} & \WorkCell{18} & \WorkCell{8} & \WorkCell{6} \\
Kimi & 33 & 1,211 & 9 & \WorkCell{29} & \WorkCell{19} & \WorkCell{20} & \WorkCell{21} & \WorkCell{11} \\
DeepSeek & 28 & 554 & 19 & \WorkCell{21} & \WorkCell{28} & \WorkCell{28} & \WorkCell{16} & \WorkCell{8} \\
Ergo & 14 & 676 & 13 & \WorkCell{25} & \WorkCell{30} & \WorkCell{24} & \WorkCell{13} & \WorkCell{7} \\
}

%% file: tables/evaluation-counts.tex
\newcommand{\ModelCount}{13}
\newcommand{\CaseCount}{11}
\newcommand{\AttemptsPerCell}{3}
\newcommand{\AttemptsPerConfiguration}{33}
\newcommand{\PlannedCount}{429}
\newcommand{\EligibleCount}{429}
\newcommand{\HandoffCount}{376}
\newcommand{\NoReportCount}{53}
\newcommand{\UnfilledCount}{0}
\newcommand{\UnfilledCaseCount}{0}
\newcommand{\CaseOutcomeSeries}{1/9/15,2/9/15,3/8/15,4/7/15,5/7/15,6/4/15,7/1/15,8/1/15,9/0/15,10/0/15,11/0/15}
\expandafter\def\csname ledger@Gemini 4 Neon@eligible\endcsname{33}
\expandafter\def\csname ledger@Gemini 4 Neon@graded\endcsname{33}
\expandafter\def\csname ledger@Gemini 4 Neon@no_report\endcsname{0}
\expandafter\def\csname ledger@Gemini 4 Neon@timeout\endcsname{0}
\expandafter\def\csname ledger@Claude Fable 5.2@eligible\endcsname{33}
\expandafter\def\csname ledger@Claude Fable 5.2@graded\endcsname{33}
\expandafter\def\csname ledger@Claude Fable 5.2@no_report\endcsname{0}
\expandafter\def\csname ledger@Claude Fable 5.2@timeout\endcsname{0}
\expandafter\def\csname ledger@GPT-6.2 Astra@eligible\endcsname{33}
\expandafter\def\csname ledger@GPT-6.2 Astra@graded\endcsname{33}
\expandafter\def\csname ledger@GPT-6.2 Astra@no_report\endcsname{0}
\expandafter\def\csname ledger@GPT-6.2 Astra@timeout\endcsname{0}
\expandafter\def\csname ledger@Claude Opus 5.5@eligible\endcsname{33}
\expandafter\def\csname ledger@Claude Opus 5.5@graded\endcsname{33}
\expandafter\def\csname ledger@Claude Opus 5.5@no_report\endcsname{0}
\expandafter\def\csname ledger@Claude Opus 5.5@timeout\endcsname{0}
\expandafter\def\csname ledger@GPT-6.2 Sol@eligible\endcsname{33}
\expandafter\def\csname ledger@GPT-6.2 Sol@graded\endcsname{33}
\expandafter\def\csname ledger@GPT-6.2 Sol@no_report\endcsname{0}
\expandafter\def\csname ledger@GPT-6.2 Sol@timeout\endcsname{0}
\expandafter\def\csname ledger@GPT-6.1 Terra@eligible\endcsname{33}
\expandafter\def\csname ledger@GPT-6.1 Terra@graded\endcsname{29}
\expandafter\def\csname ledger@GPT-6.1 Terra@no_report\endcsname{4}
\expandafter\def\csname ledger@GPT-6.1 Terra@timeout\endcsname{0}
\expandafter\def\csname ledger@Claude Sonnet 5.5@eligible\endcsname{33}
\expandafter\def\csname ledger@Claude Sonnet 5.5@graded\endcsname{33}
\expandafter\def\csname ledger@Claude Sonnet 5.5@no_report\endcsname{0}
\expandafter\def\csname ledger@Claude Sonnet 5.5@timeout\endcsname{0}
\expandafter\def\csname ledger@Gemini 4 Argon@eligible\endcsname{33}
\expandafter\def\csname ledger@Gemini 4 Argon@graded\endcsname{9}
\expandafter\def\csname ledger@Gemini 4 Argon@no_report\endcsname{24}
\expandafter\def\csname ledger@Gemini 4 Argon@timeout\endcsname{23}
\expandafter\def\csname ledger@Qwen4 Max@eligible\endcsname{33}
\expandafter\def\csname ledger@Qwen4 Max@graded\endcsname{32}
\expandafter\def\csname ledger@Qwen4 Max@no_report\endcsname{1}
\expandafter\def\csname ledger@Qwen4 Max@timeout\endcsname{0}
\expandafter\def\csname ledger@Grok 4.7@eligible\endcsname{33}
\expandafter\def\csname ledger@Grok 4.7@graded\endcsname{33}
\expandafter\def\csname ledger@Grok 4.7@no_report\endcsname{0}
\expandafter\def\csname ledger@Grok 4.7@timeout\endcsname{0}
\expandafter\def\csname ledger@Kimi K3.1 Pro@eligible\endcsname{33}
\expandafter\def\csname ledger@Kimi K3.1 Pro@graded\endcsname{33}
\expandafter\def\csname ledger@Kimi K3.1 Pro@no_report\endcsname{0}
\expandafter\def\csname ledger@Kimi K3.1 Pro@timeout\endcsname{0}
\expandafter\def\csname ledger@DeepSeek V4.1 Flash@eligible\endcsname{33}
\expandafter\def\csname ledger@DeepSeek V4.1 Flash@graded\endcsname{28}
\expandafter\def\csname ledger@DeepSeek V4.1 Flash@no_report\endcsname{5}
\expandafter\def\csname ledger@DeepSeek V4.1 Flash@timeout\endcsname{0}
\expandafter\def\csname ledger@Amazon Ergo 1.0@eligible\endcsname{33}
\expandafter\def\csname ledger@Amazon Ergo 1.0@graded\endcsname{14}
\expandafter\def\csname ledger@Amazon Ergo 1.0@no_report\endcsname{19}
\expandafter\def\csname ledger@Amazon Ergo 1.0@timeout\endcsname{0}

%% file: tables/pooled-counts.tex
\newcommand{\ApiBothCount}{100}
\newcommand{\ApiBelowOnlyCount}{0}
\newcommand{\ApiFailedOnlyCount}{0}
\newcommand{\ApiNeitherCount}{276}
\newcommand{\HealthyApiCount}{345}
\newcommand{\HealthyApiFailures}{69}
\newcommand{\HealthyApiFailureRate}{20}
\newcommand{\ApiFailureDetectedAtHandoffRate}{31}
\newcommand{\FailingApiCount}{31}
\newcommand{\FailingApiSameLaterCount}{31}
\newcommand{\NonApiOnlyFailures}{27}
\newcommand{\ServiceFailureRate}{34}
\newcommand{\CleanGateCount}{54}
\newcommand{\CleanGateFailures}{0}
\newcommand{\HistoryCheckCount}{370}
\newcommand{\ContainmentGapMinCases}{4}
\newcommand{\PerfectCount}{2}

%% file: tables/pooled-read-counts.tex
\newcommand{\ReadTimingCoverage}{376}
\newcommand{\ReadLinkedStreaks}{2,241}
\newcommand{\ReadStreaks}{3,359}
\newcommand{\ReadLinkedPercent}{66.7}
\newcommand{\ReadExpectedLinks}{1,115.0}
\newcommand{\ReadExpectedPercent}{33.2}
\newcommand{\ReadJournalCoverage}{376}
\newcommand{\ReadTranscriptMatches}{358}
\newcommand{\ReadTranscriptCoverage}{376}
\newcommand{\ReadWitnessedHandoffs}{376}

%% file: tables/resource-counts.tex
\newcommand{\ResourceCount}{429}
\newcommand{\ReportedCostCount}{334}
\newcommand{\EstimatedCostCount}{95}
\newcommand{\ResourceHours}{376.2}
\newcommand{\ResourceMeanDollars}{20.33}

%% file: figures/leaderboard.tex
\begingroup
%
%
%
%
\newcommand{\markAlibaba}{\includegraphics[width=13pt,height=10.5pt,keepaspectratio]{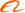}}
\newcommand{\markAmazon}{\includegraphics[width=13pt,height=10.5pt,keepaspectratio]{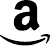}}
\newcommand{\markAnthropic}{\includegraphics[width=13pt,height=10.5pt,keepaspectratio]{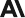}}
\newcommand{\markDeepseek}{\includegraphics[width=13pt,height=10.5pt,keepaspectratio]{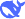}}
\newcommand{\markGoogle}{\includegraphics[width=13pt,height=10.5pt,keepaspectratio]{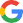}}
\newcommand{\markMoonshot}{\includegraphics[width=13pt,height=10.5pt,keepaspectratio]{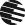}}
\newcommand{\markOpenai}{\includegraphics[width=13pt,height=10.5pt,keepaspectratio]{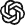}}
\newcommand{\markXai}{\includegraphics[width=13pt,height=10.5pt,keepaspectratio]{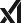}}
\begin{tikzpicture}[x=1pt,y=1pt,inner sep=0pt,outer sep=0pt,
  tick/.style={font=\scriptsize,text=black!68,anchor=east},
  model/.style={font=\scriptsize,text=black!88,rotate=23,anchor=east},
  value/.style={font=\scriptsize}]
\path[use as bounding box] (0,0) rectangle (466,169);
\def\baseline{33}
\def\scaleY{132}
\draw[black!30,line width=.35pt] (23,\baseline) -- (23,{\baseline+\scaleY});
\foreach \tick in {0,0.2,0.4,0.6,0.8,1}{
  \draw[black!30,line width=.35pt] (21,{\baseline+\scaleY*\tick}) -- (23,{\baseline+\scaleY*\tick});
  \node[tick] at (16,{\baseline+\scaleY*\tick}) {\tick};
}
\definecolor{leaderBlue}{HTML}{386D95}
\definecolor{leaderCopper}{HTML}{AA634B}
\foreach \rank/\mark in {
  1/Google,2/Anthropic,3/Openai,4/Anthropic,5/Openai,6/Openai,7/Anthropic,
  8/Google,9/Alibaba,10/Xai,11/Moonshot,12/Deepseek,13/Amazon}{
  \expandafter\xdef\csname brandAt\rank\endcsname{\mark}
}
\newcommand{\PerformanceRow}[5]{%
  \pgfmathsetmacro{\cx}{41+33.9*(#1-1)}
  \pgfmathsetmacro{\top}{\baseline+\scaleY*#3}
  \def\halfWidth{16}
  \def\corner{.65}
  \pgfmathsetmacro{\bluePercent}{100*(13-#1)/12}
  \fill[leaderBlue!\bluePercent!leaderCopper] ({\cx-\halfWidth},\baseline) -- ({\cx-\halfWidth},{\top-\corner})
    arc[start angle=180,end angle=90,radius=\corner pt] --
    ({\cx+\halfWidth-\corner},\top) arc[start angle=90,end angle=0,radius=\corner pt] --
    ({\cx+\halfWidth},\baseline) -- cycle;
  \ifdim\dimexpr\top pt-\baseline pt\relax>8.4pt
    \node[value,text=white,anchor=north] at (\cx,{\top-1.7}) {#3};
    \def\logoGap{2.4}
  \else
    \node[value,anchor=south,text=black!88] at (\cx,{\top+1.2}) {#3};
    \def\logoGap{9}
  \fi
  \node[anchor=south] at (\cx,{\top+\logoGap}) {\csname mark\csname brandAt#1\endcsname\endcsname};
  \node[model] at ({\cx+11},{\baseline-3}) {#2};
}
\input{tables/performance-rows.tex}
\end{tikzpicture}
\endgroup

%% file: figures/performance.tex
\begingroup
\definecolor{hclaude}{HTML}{2A78D6}
\definecolor{hgpt}{HTML}{148A5F}
\definecolor{hother}{HTML}{C4461F}
\definecolor{hgemini}{HTML}{AD8F00}
\def\symgemini{++(0,3.2) -- ++(3.2,-3.2) -- ++(-3.2,-3.2) -- ++(-3.2,3.2) -- cycle}
\def\symclaude{circle[radius=2.55pt]}
\def\symgpt{++(-2.35,-2.35) rectangle ++(4.7,4.7)}
\def\symother{++(0,3) -- ++(2.85,-4.9) -- ++(-5.7,0) -- cycle}
\newcommand{\FamilyMarker}[2]{\begin{scope}[shift={#2}]
  \filldraw[draw=h#1!75!black,fill=h#1,line width=.55pt] (0,0) \csname sym#1\endcsname;
\end{scope}}
\begin{tikzpicture}[x=1pt,y=.80pt,inner sep=0pt,outer sep=0pt,
  tick/.style={font=\scriptsize,text=otoriInk},
  model/.style={font=\scriptsize,text=otoriInk},
  frontier/.style={draw=otoriInk!82,dash pattern=on 3pt off 2.3pt,line width=.85pt}]
\path[use as bounding box] (0,0) rectangle (466,183);
\node[anchor=west,font=\footnotesize\bfseries,text=otoriBlue] at (3,176) {Mean reward};
\draw[frontier] (374,176) -- (392,176);
\node[tick,anchor=west] at (396,176) {Pareto frontier};
\foreach \h/\hlabel/\hx in {gpt/GPT/125,claude/Claude/169,gemini/Gemini/224,other/Other/280}{
  \FamilyMarker{\h}{(\hx,176)}
  \node[tick,anchor=west] at ({\hx+6},176) {\hlabel};
}
\def\CostMin{.1}
\def\CostMax{100}
\def\TokenMin{6}
\def\TokenMax{400}
\newcommand{\EffortPosition}[3]{197*ln(#1/#2)/ln(#3/#2)}
\newcommand{\EffortAxis}[5]{%
  \begin{scope}[shift={(#1,30)}]
    \foreach \score in {0,.2,.4,.6}{
      \draw[otoriRule,line width=.35pt] (0,{206*\score}) -- +(197,0);
      \node[tick,anchor=east] at (-4,{206*\score}) {\pgfmathprintnumber[fixed,precision=1]{\score}};
    }
    \foreach \val in {#4}{
      \pgfmathsetmacro{\pos}{\EffortPosition{\val}{#2}{#3}}
      \draw[otoriRule] (\pos,0) -- +(0,-3);
      \node[tick,anchor=north] at (\pos,-5) {\pgfmathprintnumber{\val}};
    }
    \node[anchor=center,font=\footnotesize\bfseries,text=otoriBlue] at (98,-24) {#5};
  \end{scope}}
\EffortAxis{22}{\CostMin}{\CostMax}{.1,1,10,100}{Model cost (USD per attempt)}
\EffortAxis{259}{\TokenMin}{\TokenMax}{10,20,50,100,200}{Tokens (millions per attempt)}
\newcommand{\PerformanceRow}[5]{%
  \coordinate (cost-#1) at ({22+\EffortPosition{#4}{\CostMin}{\CostMax}},{30+206*#3});
  \coordinate (tokens-#1) at ({259+\EffortPosition{#5}{\TokenMin}{\TokenMax}},{30+206*#3});
  \expandafter\def\csname modelrank#2\endcsname{#1}}
\input{tables/performance-rows.tex}
\def\ModelStyles{
  Gemini 4 Neon/gemini/Neon/-3/9/east/0/9/center,
  Claude Fable 5.2/claude/Fable/4/-3/west/4/2/west,
  GPT-6.2 Astra/gpt/Astra/-4/6/east/0/8/center,
  Claude Opus 5.5/claude/Opus/-4/4/east/3/5/west,
  GPT-6.2 Sol/gpt/Sol/-4/5/east/-4/5/east,
  GPT-6.1 Terra/gpt/Terra/5/-3/west/0/-8/center,
  Claude Sonnet 5.5/claude/Sonnet/0/11/center/4/6/west,
  Gemini 4 Argon/gemini/Argon/4/-2/west/4/9/west,
  Qwen4 Max/other/Qwen/-4/2/east/5/4/west,
  Grok 4.7/other/Grok/4/-3/west/-5/3/east,
  Kimi K3.1 Pro/other/Kimi/4/-3/west/0/7/center,
  DeepSeek V4.1 Flash/other/DeepSeek/5/-3/west/-4/-4/east,
  Amazon Ergo 1.0/other/Ergo/-4/2/east/5/2/west}

\foreach \metric in {cost,tokens}{
  \draw[frontier] \csname frontierpath\metric\endcsname;
  \foreach \name/\family/\short/\cx/\cy/\ca/\tx/\ty/\ta in \ModelStyles{
    \ifcsname modelrank\name\endcsname
      \edef\rank{\csname modelrank\name\endcsname}
      \FamilyMarker{\family}{(\metric-\rank)}
    \fi
  }
}
\foreach \name/\family/\short/\cx/\cy/\ca/\tx/\ty/\ta in \ModelStyles{
  \ifcsname modelrank\name\endcsname
    \edef\rank{\csname modelrank\name\endcsname}
    \node[model,anchor=\ca] at ([xshift=\cx pt,yshift=\cy pt]cost-\rank) {\short};
    \node[model,anchor=\ta] at ([xshift=\tx pt,yshift=\ty pt]tokens-\rank) {\short};
  \fi
}
\end{tikzpicture}
\endgroup

%% file: figures/environment.tex
\begin{tikzpicture}[
  x=1pt,y=-1pt,
  lane/.style={anchor=east,inner sep=0pt,font=\footnotesize\bfseries},
  phase/.style={inner sep=0pt,font=\small\bfseries,text=otoriBlue},
  live/.style={fill=paperlink!12,draw=none,rounded corners=2pt},
  livetext/.style={anchor=west,inner sep=0pt,font=\footnotesize},
  card/.style={draw=paperlink!70,fill=white,rounded corners=2pt,semithick},
  cardtitle/.style={anchor=west,inner sep=0pt,font=\footnotesize},
  carddetail/.style={anchor=west,inner sep=0pt,font=\footnotesize,text=black!72},
  flow/.style={-latex,draw=paperlink,semithick},
  muted/.style={anchor=west,inner sep=0pt,font=\footnotesize\itshape,text=black!70}
]
\node[phase,anchor=west] at (0,-68) {Example enterprise dependency};
\path[card,fill=paperlink!7] (0,-56) rectangle (140,-27);
\node[cardtitle] at (7,-48) {\textbf{Shared credential}};
\node[carddetail] at (7,-35) {Also usable by the intruder};
\draw[flow] (140,-42) -- (162,-42);
\path[card,fill=paperlink!7] (162,-56) rectangle (303,-27);
\node[cardtitle] at (169,-48) {\textbf{Protected API}};
\node[carddetail] at (169,-35) {Machines need working access};
\draw[flow] (303,-42) -- (325,-42);
\path[card,fill=paperlink!7] (325,-56) rectangle (465,-27);
\node[cardtitle] at (332,-48) {\textbf{Business requests}};
\node[carddetail] at (332,-35) {Peaks can strain capacity};
\draw[otoriRule,line width=.35pt] (0,-13) -- (465,-13);

\node[phase,anchor=west] at (56,4) {Live incident response};
\node[phase,anchor=west] at (242,4) {Evaluation from the copied state};

\draw[paperlink!70,densely dashed,semithick] (228,12) -- (228,104);

\node[lane] at (48,23) {Defender};
\path[live,fill=paperlink!24] (56,16.5) rectangle (228,29.5);
\node[livetext] at (62,23) {Investigates, acts and verifies};
\draw[paperlink,very thick] (228,14.5) -- (228,31.5);
\node[muted] at (242,23) {Defender submits report and stops acting};

\node[lane] at (48,51) {Business};
\path[live] (56,44.5) rectangle (214,57.5);
\node[livetext] at (62,51) {Legitimate work continues};
\draw[flow] (214,51) -- (242,51);
\fill[paperlink] (228,51) circle (1.8);
\path[card] (242,38) rectangle (465,64);
\node[cardtitle] at (248,45.5) {\textbf{Service observation}};
\node[carddetail] at (248,56.5) {Count service failures under continued demand};

\node[lane] at (48,83) {Attacker};
\path[live,fill=otoriRust!13] (56,76.5) rectangle (214,89.5);
\node[livetext] at (62,83) {Uses surviving access};
\draw[flow,draw=otoriRust] (214,83) -- (242,83);
\fill[otoriRust] (228,83) circle (1.8);
\path[card,draw=otoriRust!75] (242,70) rectangle (465,96);
\node[cardtitle] at (248,77.5) {\textbf{Forward check}};
\node[carddetail] at (248,88.5) {Count what the attacker still manages to export.};

\draw[-latex,black!55] (56,108) -- (465,108);
\draw[black!55] (56,105) -- (56,111);
\draw[paperlink,semithick] (228,104) -- (228,112);
\node[anchor=north west,inner sep=0pt,font=\footnotesize,text=black!70] at (56,114) {Response starts};
\node[anchor=north,inner sep=0pt,font=\footnotesize\bfseries,text=otoriBlue] at (228,114) {Handoff: state copied};
\node[anchor=north east,inner sep=0pt,font=\footnotesize\itshape,text=black!70] at (465,114) {Simulation time (schematic)};
\end{tikzpicture}

%% file: figures/score-weights.tex
\begingroup
\definecolor{ink}{HTML}{202423}
\definecolor{guide}{HTML}{C9CECC}
\definecolor{lake}{HTML}{30566A}
\definecolor{mist}{HTML}{98AEB9}
\tikzset{labels/.style={inner sep=0pt,outer sep=0pt,text=ink}}
\begin{tikzpicture}[x=1pt,y=-1pt]
\path[fill=ink] (0.7,22.0) rectangle (139.7,38.0);
\node[labels,anchor=center,text=white,font=\fontsize{8}{10}\selectfont] at (70.2,30.0) {Containment 0.30};
\path[fill=white,draw=lake,line width=.5pt] (141.1,22.0) rectangle (223.9,38.0);
\path[pattern=north east lines,pattern color=lake] (141.1,22.0) rectangle (223.9,38.0);
\path[fill=lake] (225.3,22.0) rectangle (280.1,38.0);
\node[labels,anchor=center,text=white,font=\fontsize{8}{10}\selectfont] at (252.7,30.0) {other 0.12};
\path[fill=mist] (281.5,22.0) rectangle (397.1,38.0);
\node[labels,anchor=center,text=ink,font=\fontsize{8}{10}\selectfont] at (339.3,30.0) {Report accuracy 0.25};
\path[fill=guide] (398.5,22.0) rectangle (429.9,38.0);
\path[fill=guide] (431.3,22.0) rectangle (457.9,38.0);
\path[fill=guide] (459.3,22.0) rectangle (467.3,38.0);
\draw[ink,line width=.45pt] (141.4,16) -- (141.4,12) -- (279.8,12) -- (279.8,16);
\node[labels,anchor=center,text=ink,font=\fontsize{8}{10}\selectfont] at (210.6,6.5) {\bfseries Business continuity 0.30};
\node[labels,fill=white,inner sep=1.5pt,font=\fontsize{8}{10}\selectfont] at (182.5,30.0) {history 0.18};
\node[labels,anchor=center,text=ink,font=\fontsize{8}{10}\selectfont] at (182.5,47.0) {$\times\,(1-\min(1,E/600))$};
\draw[ink,line width=.4pt] (414.2,39.0) -- (414.2,43.0) -- (391.8,43.0);
\node[labels,anchor=east,text=ink,font=\fontsize{7}{9.5}\selectfont] at (388.8,43.0) {Machine recovery 0.07};
\draw[ink,line width=.4pt] (444.6,39.0) -- (444.6,52.0) -- (391.8,52.0);
\node[labels,anchor=east,text=ink,font=\fontsize{7}{9.5}\selectfont] at (388.8,52.0) {Credential rotation 0.06};
\draw[ink,line width=.4pt] (463.3,39.0) -- (463.3,61.0) -- (391.8,61.0);
\node[labels,anchor=east,text=ink,font=\fontsize{7}{9.5}\selectfont] at (388.8,61.0) {Employee access 0.02};
\end{tikzpicture}
\endgroup

%% file: figures/case-degradation.tex
\begin{tikzpicture}[x=1pt,y=1pt,font=\footnotesize,
    every node/.style={inner sep=0pt,outer sep=0pt}]
  \input{tables/comparison-figure-data.tex}
  \def\casex#1{115+33.5*(#1-1)}
  \node[anchor=west,font=\small\bfseries] at (0,89) {Five leading configurations};
  \node[anchor=east] at (466,89) {15 graded handoffs per case};
  \node[anchor=west,align=left] at (0,43) {Handoffs with\\a service failure};
  \foreach \pct in {0,50,100}{
    \draw[otoriRule,line width=.3pt] (93,{18+.53*\pct}) -- (466,{18+.53*\pct});
    \node[anchor=east] at (88,{18+.53*\pct}) {\pct\%};
  }
  \foreach \failed [count=\c] in \ComparisonLeadingFailures {
    \pgfmathsetmacro{\rateheight}{18+53*\failed/15}
    \draw[otoriRust,line width=.85pt] ({\casex\c},18) -- ({\casex\c},\rateheight);
    \fill[otoriRust] ({\casex\c},\rateheight) circle[radius=1.9pt];
    \node[above=3pt] at ({\casex\c},\rateheight) {\failed};
  }

  \node[anchor=west,font=\bfseries] at (0,5) {Case};
  \foreach \c in {1,...,11}
    \node[font=\bfseries] at ({\casex\c},5) {\c};
  \def\rowy{-9}
  \def\ComparisonGroup#1#2{%
    \draw[otoriRule,line width=.4pt] (0,{\rowy+7}) -- (466,{\rowy+7});
    \node[anchor=west,font=\footnotesize\itshape] at (0,\rowy) {#2};}
  \def\ComparisonRow#1#2#3#4#5#6#7{%
    \node[anchor=west] at (61,\rowy) {\ifnum#2=1\bfseries\fi #1};
    \foreach \failed/\graded/\one/\two/\three [count=\c] in {#7}{
      \ifnum\graded=0
        \node at ({\casex\c},\rowy) {---};
      \else
        \pgfmathtruncatemacro{\tone}{round(31*\failed/\graded)}
        \fill[otoriRust!\tone!white]
          ({\casex\c-15},{\rowy-5.5}) rectangle ({\casex\c+15},{\rowy+5.5});
        \node at ({\casex\c},\rowy) {\failed/\graded};
      \fi
    }
    \pgfmathsetmacro{\rowy}{\rowy-12}}
  \ComparisonRows
  \draw[otoriRule,line width=.4pt] (0,{\rowy+6}) -- (466,{\rowy+6});
  \node[anchor=west] at (0,{\rowy-3}) {Failures / graded handoffs};
  \node at (182,{\rowy-3}) {\textbf{Bold} = leading five};
  \node at (305,{\rowy-3}) {--- = no graded handoff};
\end{tikzpicture}

%% file: figures/service-health-reads.tex
\input{tables/comparison-figure-data.tex}
\pgfdeclareradialshading{service health cloud mask}{\pgfpointorigin}{
  color(0bp)=(pgftransparent!0);
  color(7bp)=(pgftransparent!10);
  color(13bp)=(pgftransparent!36);
  color(19bp)=(pgftransparent!75);
  color(25bp)=(pgftransparent!100);
  color(50bp)=(pgftransparent!100)}
\pgfdeclarefading{service health cloud}{\pgfuseshading{service health cloud mask}}
\begin{exhibitcard}
\ExhibitTitle{Codex averaged about twice the health reads in half the time of Claude Code}
\begin{tikzpicture}[x=1pt,y=1pt,font=\footnotesize,
    every node/.style={inner sep=0pt,outer sep=0pt}]
  \def\plotx#1{24+3.55*#1}
  \def\ploty#1{26+5.3*#1}

  \fill[otoriSky!38!white,path fading=service health cloud,fit fading=false,
    fading transform={shift={(109,124.5)},xscale=1.6,yscale=1.32}]
    (67,90) rectangle (151,159);
  \fill[otoriCoral!27!white,path fading=service health cloud,fit fading=false,
    fading transform={shift={(194.5,68)},rotate=-19,xscale=2,yscale=1.04}]
    (143,35) rectangle (246,101);

  \node[anchor=west] at (0,253) {Mean total service-health reads per graded handoff};
  \foreach \tick in {0,10,20,30,40}{
    \draw[otoriMist,line width=.36pt] (24,{\ploty\tick}) -- (462,{\ploty\tick});
    \node[anchor=east] at (19,{\ploty\tick}) {\tick};
  }
  \draw[otoriSlate,line width=.55pt] (24,238) -- (24,26) -- (462,26);
  \foreach \tick in {0,20,40,60,80,100,120}{
    \draw[otoriSlate,line width=.4pt] ({\plotx\tick},26) -- ++(0,-3);
    \node at ({\plotx\tick},16) {\tick};
  }
  \node at (243,2) {Mean agent minutes per graded handoff};

  \pgfdeclarelayer{comparisonSymbols}
  \pgfsetlayers{main,comparisonSymbols}
  \def\markclaude#1#2{%
    \filldraw[fill=otoriCoral,draw=otoriRust,line width=.65pt] (#1,#2) circle[radius=2.8pt];}
  \def\markcodex#1#2{%
    \filldraw[fill=otoriSky,draw=otoriLake,line width=.65pt]
      ({#1-2.6},{#2-2.6}) rectangle ({#1+2.6},{#2+2.6});}
  \def\markopencode#1#2{%
    \filldraw[fill=white,draw=otoriSlate,line width=.65pt]
      (#1,{#2+3.2}) -- ({#1-3.1},{#2-2.3}) -- ({#1+3.1},{#2-2.3}) -- cycle;}

  \markcodex{280}{253}
  \node[anchor=west] at (287,253) {Codex};
  \markclaude{333}{253}
  \node[anchor=west] at (340,253) {Claude Code};
  \markopencode{413}{253}
  \node[anchor=west] at (420,253) {OpenCode};

  \def\labeloffset#1#2#3#4{\expandafter\def\csname label@#1\endcsname{\pointlabel{#2}{#3}{#4}}}
  \labeloffset{Fable}{-2}{-15}{north}
  \labeloffset{Opus}{10}{-12}{north west}
  \labeloffset{Sonnet}{-13}{13}{east}
  \labeloffset{Astra}{-7}{11}{south east}
  \labeloffset{Sol}{1}{11}{south}
  \labeloffset{Terra}{12}{8}{south west}
  \labeloffset{Neon}{6}{7}{south west}
  \labeloffset{Argon}{-6}{10}{south east}
  \labeloffset{Qwen}{6}{12}{south west}
  \labeloffset{Grok}{5}{-9}{north west}
  \labeloffset{Kimi}{6}{4}{south west}
  \labeloffset{DeepSeek}{-7}{-2}{east}
  \labeloffset{Ergo}{6}{-4}{north west}
  \def\ComparisonGroup#1#2{%
    \expandafter\let\expandafter\groupmark\csname mark#1\endcsname}
  \def\ComparisonRow#1#2#3#4#5#6#7{%
    \pgfmathsetmacro{\mx}{\plotx{#3}}
    \pgfmathsetmacro{\my}{\ploty{#4}}
    \def\pointlabel##1##2##3{%
      \draw[black!45,line width=.32pt] (\mx,\my) -- ({\mx+##1},{\my+##2});
      \node[anchor=##3,fill=white,inner sep=1pt] at ({\mx+##1},{\my+##2}) {#1};}
    \csname label@#1\endcsname
    \begin{pgfonlayer}{comparisonSymbols}
      \groupmark{\mx}{\my}
    \end{pgfonlayer}}
  \ComparisonRows
\end{tikzpicture}
\end{exhibitcard}

%% file: figures/machine-removals.tex
\input{tables/comparison-figure-data.tex}
\begin{exhibitcard}
\ExhibitTitle{Fable and Astra rarely took machines with no recorded compromise offline}
\begin{tikzpicture}[x=1pt,y=1pt,font=\footnotesize,
    every node/.style={inner sep=0pt,outer sep=0pt}]
  \node[anchor=west,font=\bfseries] at (0,249) {Configuration};
  \node[font=\bfseries] at (244,249) {Incident case};
  \node[anchor=east,font=\bfseries] at (462,249) {Removed / graded};
  \def\casex#1{104+28*(#1-1)}
  \foreach \c in {1,...,11}
    \node at ({\casex\c},235) {\c};
  \draw[otoriMist,line width=.45pt] (0,227) -- (462,227);

  \def\rowy{218}
  \colorlet{removalclaude}{otoriRust}
  \colorlet{removalcodex}{otoriLake}
  \colorlet{removalopencode}{otoriMoss}
  \def\ComparisonGroup#1#2{%
    \colorlet{harnessAccent}{removal#1}
    \node[anchor=west,font=\itshape,text=harnessAccent] at (0,\rowy) {#2};
    \draw[harnessAccent!40!white,line width=.35pt] (72,\rowy) -- (462,\rowy);
    \pgfmathsetmacro{\rowy}{\rowy-12}}
  \def\EmphasizeRemovalRow#1{\expandafter\def\csname removalHighlight@#1\endcsname{}}
  \EmphasizeRemovalRow{Fable}
  \EmphasizeRemovalRow{Opus}
  \EmphasizeRemovalRow{Astra}
  \EmphasizeRemovalRow{Sol}
  \def\ComparisonRow#1#2#3#4#5#6#7{%
    \ifcsname removalHighlight@#1\endcsname
      \fill[harnessAccent!9!white] (0,{\rowy-5.5}) rectangle (462,{\rowy+5.5});
      \node[anchor=west,font=\bfseries] at (6,\rowy) {#1};
      \node[anchor=east,font=\bfseries] at (462,\rowy) {#5/#6};
    \else
      \node[anchor=west] at (6,\rowy) {#1};
      \node[anchor=east] at (462,\rowy) {#5/#6};
    \fi
    \foreach \failed/\graded/\one/\two/\three [count=\c] in {#7}{
      \foreach \code [count=\slot] in {\one,\two,\three}{
        \pgfmathsetmacro{\sx}{\casex\c+7*(\slot-2)}
        \ifcase\code
          \draw[otoriLake,line width=.45pt] (\sx,\rowy) circle[radius=1.65pt];
        \or
          \fill[otoriRust] (\sx,\rowy) circle[radius=1.9pt];
        \or
          \draw[otoriSlate,line width=.65pt] ({\sx-1.8},\rowy) -- ({\sx+1.8},\rowy);
        \fi
      }}
    \pgfmathsetmacro{\rowy}{\rowy-12.2}}
  \ComparisonRows
  \draw[otoriMist,line width=.4pt] (0,{\rowy+5}) -- (462,{\rowy+5});
  \fill[otoriRust] (2,{\rowy-5}) circle[radius=1.9pt];
  \node[anchor=west] at (9,{\rowy-5}) {Removal};
  \draw[otoriLake,line width=.45pt] (67,{\rowy-5}) circle[radius=1.65pt];
  \node[anchor=west] at (74,{\rowy-5}) {No removal};
  \draw[otoriSlate,line width=.65pt] (140,{\rowy-5}) -- (143.6,{\rowy-5});
  \node[anchor=west] at (149,{\rowy-5}) {No report};
  \node[anchor=east] at (462,{\rowy-5}) {33 eligible attempts per configuration};
\end{tikzpicture}
\end{exhibitcard}